%% file: arxiv.tex
\documentclass{article}
\PassOptionsToPackage{preprint}{icml2027}
\input{shared/preamble}
\hypersetup{pdfsubject={Preprint}}

\newcommand{\paperAuthor}[2]{%
  \mbox{\textbf{#1}\textsuperscript{#2}}\addtofullauthorlist{#1}}
\makeatletter
\newcommand{\printPreprintNotice}{%
  \begingroup
    \let\thefootnote\relax
    \footnotetext{\textit{Preprint.}}%
    \global\icml@noticeprintedtrue
  \endgroup}
\makeatother

\begin{document}
\twocolumn[
  \icmltitle{\paperTitle}
  \begin{icmlauthorlist}
    \input{public/authors}
    \input{public/links}
  \end{icmlauthorlist}
  \vskip 0.18in
]
\printPreprintNotice

\input{shared/body}

\end{document}

%% file: shared/preamble.tex
\ifdefined\pdfcompresslevel\pdfcompresslevel=9\relax\fi

\usepackage{microtype}
\usepackage{graphicx}
\usepackage{subcaption}
\usepackage{booktabs}
\usepackage{multirow}
\usepackage{tabularx}
\usepackage{array}
\PassOptionsToPackage{hyphens}{url}
\usepackage{hyperref}

\usepackage{icml2027}

\usepackage{tikz}
\usepackage{colortbl}
\definecolor{paperInk}{HTML}{24292E}
\definecolor{paperMuted}{HTML}{586069}
\definecolor{paperRule}{HTML}{CDD2D7}
\definecolor{paperTeal}{HTML}{316E6B}
\definecolor{scorebg}{RGB}{226,242,240}
\definecolor{scoreink}{RGB}{12,83,82}
\usepackage{amsmath}
\usepackage{amssymb}
\usepackage{mathtools}
\usepackage{amsthm}
\usepackage[capitalize,noabbrev]{cleveref}

\newcommand{\method}{\textsc{ProxyAnything}}
\newcommand{\dataset}{\textsc{ProxyAnything-200K}}
\newcommand{\spatialbench}{\mbox{SpatialVID-100}}
\newcommand{\gamebench}{\mbox{Game-100}}

\newcommand{\paperTitle}{ProxyAnything: Scalable Video-to-Proxy Synthesis for Code World Models}
\icmltitlerunning{\paperTitle}
\icmlkeywords{Code World Models, Video-to-Proxy Synthesis, Controllable Video Generation, Multimodal Dataset}

%% file: public/authors.tex
\paperAuthor{Puyi Wang}{1,2}\quad
\paperAuthor{Jihai Zhang}{1}\quad
\paperAuthor{Guanjie Chen}{3}\quad
\paperAuthor{Dongbin Zhang}{2}\quad
\paperAuthor{Chaoda Zheng}{2}\quad
\paperAuthor{Minqi Wang}{1,2}\\[3pt]
\paperAuthor{Kangjie Chen}{2}\quad
\paperAuthor{Xiangyu Li}{2}\quad
\paperAuthor{Yu Zhang}{2}\quad
\paperAuthor{Boyang Wang}{2}\quad
\paperAuthor{Qi Dou}{1}\quad
\paperAuthor{Yu Cheng}{4}\\[5pt]
\textsuperscript{1}CUHK\qquad
\textsuperscript{2}XPeng\qquad
\textsuperscript{3}SJTU\qquad
\textsuperscript{4}NTU\\[4pt]

%% file: public/links.tex
{\small\sffamily\bfseries
  \href{https://wangpuyi.github.io/ProxyAnything-page/}{\textcolor{paperTeal}{Project Page}}%
  \quad\textcolor{paperRule}{\textbar}\quad
  \href{https://github.com/wangpuyi/ProxyAnything.git}{\textcolor{paperTeal}{GitHub}}}

%% file: shared/body.tex
\begin{abstract}
Code World Models use executable 3D programs to control video generation, but training their neural renderers requires large collections of videos paired with simplified renderings of the same scenes. For real footage, obtaining these proxies through 3D reconstruction is costly and error-prone. We show that a renderer can learn from proxies inferred directly from real footage and then follow proxies rendered by code, as both encode scene layout, object motion, and camera trajectories in a sequence of flat-shaded, low-poly views. We introduce \mbox{\method{}}, a Video-to-Proxy model that learns proxy appearance from paired images. To obtain video supervision, we guide a frozen video generator with proxy keyframes and depth, then track motion in the source footage to filter out abrupt jumps and gradual drift. Trained jointly on the retained clips and image pairs, \mbox{\method{}} ranks first overall on both real footage and gameplay benchmarks. We use this approach to build \mbox{\dataset{}}, a collection of 208,067 video--proxy pairs spanning 298.2 hours. With a renderer trained on these pairs, our system achieves 45.3\% lower relative depth error than ProxyVerse on Core150. Without fine-tuning, the renderer achieves 99.2\% accuracy on camera direction and 87.8\% on semantic edits across 50 unseen Three.js scenes.
\end{abstract}

\input{sections/01_intro}

\begin{figure*}[t]
  \centering
  \resizebox{\textwidth}{!}{\input{figures/fig2_pipeline.tex}}
  \caption{\textbf{Image-bootstrapped video-to-proxy synthesis.}
    Flames mark trainable adapters and the snowflake marks the frozen video generator. Stage~2 selects contiguous windows for V2P supervision. Of the 20,932 retained clips, 18,723 enter Stage~3 after excluding held-out sources. Counts include augmented samples but exclude repeats across the 2,213 updates.}
  \label{fig:pipeline}
\end{figure*}

\input{sections/02_related}

\input{sections/03_method}

\input{tables/tab1_v2p}

\input{sections/04_dataset}
\input{sections/05_experiments}
\input{sections/06_conclusion}

\clearpage
\section*{AI Disclosure Statement}
We used AI tools to draft and revise the manuscript, check reported metrics against evaluation records, and prepare \LaTeX{} files. Generative models supplied training proxies (\cref{sec:method}). We used vision-language models to locate people in the V2P evaluation and to identify visible changes in the Three.js experiments.

\section*{Impact Statement}
This work aims to broaden the range of real-world environments that Code World Models can learn to simulate. By varying the camera path through a scene, researchers could study how viewpoint affects a perception system's ability to track objects.

The ability to generate realistic footage of scripted events also creates a risk of misinformation. We recommend clearly labeling generated videos as synthetic. Privacy concerns extend to the proxies themselves, which can preserve the layout of private spaces and the movements of their occupants. We plan to share only proxies and pairing metadata where licenses and permissions allow. The original footage will remain with its providers.

\bibliography{references}
\bibliographystyle{icml2027}

\newpage
\appendix
\onecolumn
\input{sections/07_appendix}

%% file: sections/01_intro.tex
\section{Introduction}
\label{sec:intro}

\begin{figure*}[t]
  \centering
  \resizebox{\textwidth}{!}{\input{figures/fig1_teaser.tex}}
  \caption{\textbf{(a)} A single P2V renderer takes a first frame $I_0$ and a low-poly proxy sequence from video or code.
    \textbf{(b)} Native eight-step inference produces 151,973 of the 208,067 pairs in \dataset{} (298.2\,h).
    \textbf{(c)} The P2V model follows a drawbridge edit (A/B) and a track switch in unseen Three.js scenes.}
  \label{fig:teaser}
\end{figure*}

Code World Models (CWMs) have rapidly gained traction as a programmable paradigm for world simulation~\cite{chen2026cwm,wang2026cwm2,gong2026proxyverse,zhang2026matrixgame4}. An executable scene program specifies 3D geometry, camera motion, and event logic. A neural Proxy-to-Video (P2V) renderer synthesizes photorealistic video from an initial RGB frame and a simplified rendering of the scene, or \emph{proxy}. This division preserves programmatic control over scene dynamics while allowing the renderer to learn realistic appearance. Scaling P2V training requires a large and diverse collection of proxy and RGB video pairs aligned in space and time.

Existing pipelines achieve this alignment by recovering or accessing the underlying 3D scene. The first route, \emph{inverse reconstruction}, uses vision-language models and coding agents to recover 3D scene representations from real footage~\cite{gong2026proxyverse}. However, such iterative fitting incurs substantial per-scene cost, and errors under occlusion or articulated motion often distort object boundaries and trajectories. Alternatively, \emph{engine-based extraction} renders both streams directly from the same scene state~\cite{chen2026cwm,wang2026cwm2}. Yet visual diversity and realism remain bounded by the engine’s assets and rendering capabilities, and this route inherently excludes real-world footage as well as recordings of games with inaccessible rendering pipelines.

Our key observation is that \emph{training a programmable renderer does not require recovering an executable program for each video}. For a given RGB clip, any two programs that produce identical proxy frames along the observed camera path define the same P2V training example. We therefore map both footage and executable 3D programs to a shared \emph{Canonical Visual Proxy Interface} (\cref{fig:teaser}), whose flat-shaded, low-poly views encode scene layout, object motion, and camera trajectories. Under this interface, predicting these views directly from footage recasts data collection as Video-to-Proxy (V2P) synthesis. However, realizing this approach poses three key challenges: we must (i)~\emph{bootstrap supervision} in the absence of large paired video collections, (ii)~\emph{preserve structure and temporal consistency} while removing texture and lighting, and (iii)~\emph{generalize across real footage and gameplay} at a cost that permits large-scale synthesis.

To address these challenges, we present \method{}, a V2P model that bootstraps video supervision from paired images. We first distill a single-frame proxy generator using real and game images. Next, to synthesize temporal supervision, its predictions on three keyframes anchor proxy appearance, while depth guides a frozen video generator between them. We then apply a motion-compensated filter that compares changes along corresponding patch trajectories in the source and proxy to detect abrupt jumps and gradual drift. Finally, we jointly train a shared adapter on the retained intervals and image pairs, enabling transfer to gameplay without paired game videos. At inference, for large-scale synthesis, we use only eight native denoising steps, closely matching the object alignment of forty steps on both benchmarks (\cref{tab:v2p_main}).

Empirically, \method{} achieves the best average rank on both \spatialbench{} and \gamebench{} (\cref{tab:v2p_main}). We build \dataset{}, a collection of 208,067 video--proxy pairs (298.2~hours) spanning open-world scenes, indoor activities, and driving. On Core150, our end-to-end system reduces relative depth error by 45.3\% compared with ProxyVerse (\cref{tab:p2v_core150}). Crucially, the renderer also follows proxies rendered by code, achieving 99.2\% accuracy on camera direction and 87.8\% on semantic edits in unseen Three.js scenes (\cref{tab:threejs_control}).

We make three contributions.
\begin{itemize}
  \setlength{\itemsep}{2pt}\setlength{\parskip}{0pt}\setlength{\topsep}{2pt}
  \item We introduce \textbf{\method{}}, a V2P model that translates both real footage and gameplay into low-poly proxies in eight native denoising steps.
  \item We construct \textbf{\dataset{}}, a collection of 208,067 aligned video--proxy pairs spanning 298.2 hours across four sources.
  \item We validate \textbf{downstream P2V} on Core150 under both end-to-end and fixed-renderer settings, and demonstrate zero-shot control over camera paths and individual events in unseen Three.js scenes.
\end{itemize}

%% file: figures/fig1_teaser.tex
\begin{tikzpicture}[
  x=1cm, y=1cm, >=stealth,
  every node/.style={inner sep=0pt,outer sep=0pt,text=figInk,
                     font=\sffamily\scriptsize},
  title/.style={anchor=base west,font=\sffamily\fontsize{8.5}{10}\selectfont\bfseries},
  column/.style={anchor=base,font=\sffamily\scriptsize\bfseries},
  scene/.style={anchor=west,align=left},
  rule/.style={draw=figRule,line width=0.45pt},
  flow/.style={->,draw=figArrow,line width=0.65pt},
  op/.style={right=3pt,text=figMuted,font=\sffamily\fontsize{6.5}{7.5}\selectfont}
]
\definecolor{figInk}{HTML}{24292E}
\definecolor{figMuted}{HTML}{586069}
\definecolor{figRule}{HTML}{CDD2D7}
\definecolor{figArrow}{HTML}{50565C}
\definecolor{figPaper}{HTML}{F5F6F7}
\definecolor{figProxy}{HTML}{316E6B}
\definecolor{figProxyBg}{HTML}{EAF4F2}
\definecolor{figEdit}{HTML}{A05B2E}

\draw[rule] (4.56,0) -- (4.56,5.09);
\draw[rule] (10.72,0) -- (10.72,5.09);
\node[title] at (0,4.86) {(a) ProxyAnything};
\node[column] at (1.08,4.39) {Training};
\node[column] at (3.30,4.39) {Inference};
\draw[rule] (0,4.22) -- (4.38,4.22);

\node at (1.08,3.94) {\strut Real video $V$};
\node at (3.30,3.94) {\strut Three.js code};
\draw[flow] (1.08,3.72) -- node[op] {V2P} (1.08,3.20);
\draw[flow] (3.30,3.72) -- node[op] {WebGL} (3.30,3.20);
\draw[draw=figProxy,fill=figProxyBg,line width=0.6pt] (0.01,2.39) rectangle (4.37,3.20);
\node[column,text=figProxy] at (2.19,2.90) {Canonical Visual Proxy Interface};
\node at (1.08,2.60) {\strut Synthesized $P$};
\node at (3.30,2.60) {\strut Rendered $P_{\mathrm{code}}$};

\foreach \x/\origin in {1.08/Real,3.30/Generated} {
  \draw[flow] (\x,2.39) -- node[fill=white,inner ysep=1.2pt,text=figMuted]
    {+ \origin{} $I_0$} (\x,1.59);
}
\draw[rule,fill=figPaper] (0.01,0.79) rectangle (4.37,1.59);
\node[column] at (2.19,1.28) {Proxy-to-video (P2V) renderer};
\node (learn) at (1.04,1.01) {\strut Train ControlNet};
\node (apply) at (3.34,1.01) {\strut Reuse weights};
\draw[flow,shorten <=2pt,shorten >=2pt] (learn.east) -- (apply.west);
\draw[flow,densely dashed] (1.08,0.34) -- (1.08,0.79);
\draw[flow] (3.30,0.79) -- (3.30,0.34);
\node at (1.08,0.13) {\strut RGB target $V$};
\node at (3.30,0.13) {\strut Output video $\hat{V}$};

\newcommand{\framewidth}{2.25cm}
\newcommand{\showpair}[5]{%
  \node at (#1,#3) {\includegraphics[width=\framewidth]{figures/fig1_assets/#4.jpg}};
  \node at (#2,#3) {\includegraphics[width=\framewidth]{figures/fig1_assets/#5.jpg}};
}

\node[title] at (4.74,4.86) {(b) Video-to-proxy synthesis};
\node[column,anchor=base west] at (4.74,4.39) {Scene};
\node[column] at (7.055,4.39) {Source RGB};
\draw[flow] (8.09,4.48) -- (8.51,4.48);
\node[column,text=figProxy] at (9.415,4.39) {V2P proxy};
\draw[rule] (4.74,4.22) -- (10.54,4.22);

\node[scene] at (4.74,3.45) {Urban\\plaza};
\node[scene] at (4.74,2.05) {Canyon\\highway};
\node[scene] at (4.74,0.63) {3D game\\(OOD)};
\foreach \y/\domain in {3.45/urban,2.05/highway,0.63/game} {
  \showpair{7.055}{9.415}{\y}{v2p_\domain_src}{v2p_\domain_proxy}
}

\node[title] at (10.90,4.86) {(c) Code-controlled video generation};
\node[column,anchor=base west] at (10.90,4.39) {Control};
\node[column,text=figProxy] at (13.665,4.39) {Three.js proxy};
\draw[flow] (14.76,4.48) -- (15.18,4.48);
\node[column] at (16.025,4.39) {P2V output};
\draw[rule] (10.90,4.22) -- (17.15,4.22);

\node[scene] at (10.90,3.45) {\textbf{Edit A}\\[1pt]\texttt{open=\textbf{false}}};
\node[scene] at (10.90,2.05) {\textbf{Edit B}\\[1pt]\texttt{open=\textcolor{figEdit}{\textbf{true}}}};
\node[scene] at (10.90,0.65) {\textbf{Railway}\\[1pt]Track switch};
\foreach \y/\event in {3.45/bridgeA,2.05/bridgeB,0.65/switchB} {
  \showpair{13.665}{16.025}{\y}{p2v_\event_proxy}{p2v_\event_out}
}
\end{tikzpicture}%

%% file: figures/fig2_pipeline.tex
\begin{tikzpicture}[
  x=1cm,y=1cm,>=stealth,
  every node/.style={inner sep=0pt,outer sep=0pt,font=\sffamily\scriptsize,text=pipeInk},
  heading/.style={anchor=base west,font=\sffamily\fontsize{8.5}{10}\selectfont\bfseries},
  labelrow/.style={anchor=base,font=\sffamily\scriptsize\bfseries},
  detail/.style={anchor=base,text=pipeMuted},
  rule/.style={draw=pipeRule,line width=0.45pt},
  flow/.style={->,draw=pipeArrow,line width=0.65pt},
  model/.style={rule,fill=pipeLight,minimum height=0.53cm,align=center}
]
\definecolor{pipeInk}{HTML}{24292E}
\definecolor{pipeMuted}{HTML}{586069}
\definecolor{pipeArrow}{HTML}{50565C}
\definecolor{pipeRule}{HTML}{CDD2D7}
\definecolor{pipeLight}{HTML}{F5F6F7}
\definecolor{pipeTeal}{HTML}{316E6B}
\definecolor{pipePale}{HTML}{EAF4F2}

\definecolor{pipeTrain}{HTML}{D66725}
\definecolor{pipeFrozen}{HTML}{3676AE}
\newcommand{\pipeFlame}[1]{%
  \begin{scope}[shift={([xshift=-6.3pt]#1.west)},x=1pt,y=1pt]
    \fill[pipeTrain]
      (-0.7,5.1) .. controls (0.1,2.0) and (-2.7,2.0) .. (-2.4,-0.2)
      .. controls (-3.0,0.3) and (-3.2,0.9) .. (-3.1,1.7)
      .. controls (-5.6,-2.2) and (-2.7,-4.8) .. (0,-4.8)
      .. controls (3.1,-4.8) and (5.1,-1.6) .. (3.0,2.1)
      .. controls (3.0,1.1) and (2.6,0.5) .. (2.0,0.1)
      .. controls (2.4,2.2) and (1.1,4.2) .. (-0.7,5.1) -- cycle;
    \fill[pipeLight] (0,-4.2) .. controls (-1.6,-4.1) and (-2.3,-2.4) .. (-0.9,-1.1)
      .. controls (-0.3,-0.5) and (0,0.1) .. (0,0.7)
      .. controls (2.6,-1.7) and (2.0,-4.2) .. (0,-4.2) -- cycle;
  \end{scope}}
\newcommand{\pipeSnowflake}[1]{%
  \begin{scope}[shift={([xshift=-7.1pt]#1.west)},x=1pt,y=1pt,
      draw=pipeFrozen,line cap=round,line join=round,line width=0.86pt]
    \foreach \angle in {0,60,...,300}{
      \draw[rotate=\angle] (0,0) -- (0,4.85)
                  (-1.27,3.75) -- (0,2.53) -- (1.27,3.75);
    }
  \end{scope}}

\node[heading] (one) at (0,4.74) {Stage 1\enspace Image distillation};
\node[heading] (two) at (4.67,4.74) {Stage 2\enspace Video bootstrapping and filtering};
\node[heading] (three) at (12.12,4.74) {Stage 3\enspace Image--video co-training};
\draw[flow,shorten <=5pt,shorten >=5pt] (one.east) -- (two.west);
\draw[flow,shorten <=5pt,shorten >=5pt] (two.east) -- (three.west);
\draw[rule] (0,4.56) -- (4.22,4.56);
\draw[rule] (4.67,4.56) -- (11.67,4.56);
\draw[rule] (12.12,4.56) -- (17.15,4.56);

\node[labelrow] at (2.11,4.19) {15,227 RGB--proxy pairs};
\node[detail] at (2.11,3.86) {7,763 real \enspace\textperiodcentered\enspace 7,464 game};
\draw[flow] (2.11,3.73) -- (2.11,3.42);
\node[model,minimum width=4.21cm] at (2.11,3.15) {};
\node[xshift=5.4pt] (imageModel) at (2.11,3.15) {\textbf{H3-Image}\quad 6-step PDD};
\pipeFlame{imageModel}
\node[labelrow] at (1.02,2.54) {Source RGB};
\draw[flow] (1.90,2.63) -- (2.39,2.63);
\node[labelrow,text=pipeTeal] at (3.20,2.54) {Proxy};
\foreach \x/\kind in {1.02/rgb,3.20/proxy} {
  \node at (\x,1.804) {\includegraphics[width=2.04cm,trim=0 0 0 4bp,clip]{figures/fig2_assets/spatial_\kind.jpg}};
  \node at (\x,0.564) {\includegraphics[width=2.04cm]{figures/fig2_assets/game_\kind.jpg}};
}

\node[labelrow] at (6.01,4.19) {Proxy keyframes};
\node[detail,text=pipeTeal] at (6.01,3.86) {First, middle, last};
\node[labelrow] at (8.60,4.19) {Geometry};
\node[detail] at (8.60,3.86) {Aligned log-depth};
\node[labelrow] at (10.74,4.19) {Content};
\node[detail] at (10.74,3.86) {Scene caption};
\foreach \x in {6.01,8.60,10.74} {\draw[flow] (\x,3.73) -- (\x,3.42);}
\node[model,minimum width=6.99cm] at (8.17,3.15) {};
\node[xshift=6pt] (frozenModel) at (8.17,3.15)
  {\textbf{H3-Union-v2}\quad Frozen weights\enspace\textperiodcentered\enspace 40 steps};
\pipeSnowflake{frozenModel}
\node[labelrow] at (8.17,2.54) {Motion-compensated temporal filtering};
\node[anchor=west] at (4.67,2.07) {RGB};
\node[anchor=west,text=pipeTeal] at (4.67,1.33) {Proxy};
\foreach \y/\kind in {2.07/rgb,1.33/proxy} {
  \node at (8.56,\y) {\includegraphics[width=6.22cm]{figures/fig2_assets/strip_\kind.png}};
  \foreach \n in {1,...,4} {
    \draw[white,line width=1.1pt] ({5.45+\n*6.22/5},\y-0.351) -- ++(0,0.702);
  }
}
\begin{scope}[shift={(5.45,0.82)},x={6.22cm/124}]
  \fill[pipeRule] (0,-0.045) rectangle (124,0.045);
  \fill[pipeTeal] (27,-0.045) rectangle (117,0.045);
  \foreach \k in {27,117} {\draw[pipeTeal,line width=0.75pt] (\k,-0.09) -- (\k,0.09);}
\end{scope}
\node[detail,anchor=base west] at (5.45,0.47) {0};
\node[detail,anchor=base east] at (11.67,0.47) {123};
\node[detail,text=pipeTeal] at (8.56,0.47) {Frames 27--116 retained in this clip};
\node[labelrow] (raw) at (6.42,0.035) {66,487 initial videos};
\node[labelrow,text=pipeTeal] (clean) at (9.92,0.035) {20,932 retained clips};
\draw[flow,shorten <=5pt,shorten >=5pt] (raw.east) -- (clean.west);

\node[labelrow] at (13.39,4.19) {23,404 video samples};
\node[labelrow] at (15.98,4.19) {8,000 image pairs};
\node[detail] at (13.39,3.86) {\resizebox{2.27cm}{!}{18,723 orig. + 4,681 aug.}};
\node[detail] at (15.98,3.86) {\resizebox{2.23cm}{!}{6,400 game + 1,600 real}};
\draw[flow] (13.39,3.73) -- (13.39,3.64) -- (14.45,3.64) -- (14.45,3.42);
\draw[flow] (15.98,3.73) -- (15.98,3.64) -- (14.82,3.64) -- (14.82,3.42);
\node[model,minimum width=5.02cm] at (14.635,3.15) {};
\node[xshift=5.4pt] (jointModel) at (14.635,3.15)
  {\textbf{H3-Ref2VA}\enspace Shared rank-32 LoRA};
\pipeFlame{jointModel}
\node[labelrow] at (14.635,2.54) {Native 8-step inference};
\newcommand{\clipstack}[4]{%
  \begin{scope}[shift={(#1,1.96)}]
    \foreach \dx in {0.07,0,-0.07} {
      \draw[draw=#2,fill=#3,line width=0.45pt]
        (\dx-0.49,\dx-0.285) rectangle (\dx+0.49,\dx+0.285);
    }
    \node[text=#2] at (-0.07,-0.07) {#4};
  \end{scope}}
\clipstack{12.83}{pipeArrow}{pipeLight}{$V$}
\node at (13.695,1.96) {$+$};
\draw[draw=pipeTeal,fill=pipePale,line width=0.45pt] (14.03,1.605) rectangle (15.01,2.175);
\node[text=pipeTeal] at (14.52,1.89) {$p_0$};
\draw[flow] (15.21,1.96) -- (15.68,1.96);
\clipstack{16.35}{pipeTeal}{pipePale}{$P$}
\node[detail] at (12.83,1.28) {RGB video};
\node[detail] at (14.52,1.28) {First proxy};
\node[detail] at (16.35,1.28) {Proxy video};
\draw[draw=pipeArrow,line width=0.55pt]
  (12.83,1.17) -- (12.83,1.06) -- (16.35,1.06) -- (16.35,1.17);
\draw[flow] (14.635,1.06) -- (14.635,0.81);
\draw[draw=pipeTeal,fill=pipePale,line width=0.6pt] (12.13,0.015) rectangle (17.14,0.81);
\node[labelrow,text=pipeTeal] at (14.635,0.51) {ProxyAnything-200K};
\node[anchor=base] at (14.635,0.18) {151,973 (8 steps) + 56,094 (40 steps)};
\end{tikzpicture}%

%% file: sections/02_related.tex
\section{Related Work}
\label{sec:related}

\subsection{World Models and Code World Models}
Interactive video models learn how a scene changes in response to camera motion~\cite{deepmind2025genie3,lingbot2026world,lingbot2026world2,h3world2026} or player actions~\cite{zhang2025matrixgame,he2025matrixgame2,wang2026matrixgame3}.
In Code World Model~\cite{chen2026cwm}, a coding agent updates an explicit world state through code. A compiler converts this state into a proxy video that guides a neural renderer.
Code World Model~2.0~\cite{wang2026cwm2} lets users choose how much motion to specify. A proxy can trace a character's path or prescribe the pose of each limb.
Both approaches train on pairs of proxy and RGB videos showing the same motion from the same viewpoint.

\subsection{Controllable Video Generation and Editing}
Video editors differ in how they specify what to change and what to preserve. Instruction-based editors infer this distinction from text~\cite{bai2025ditto}.
VACE~\cite{jiang2025vace} lets users supply depth maps or edges to constrain geometry and reference images to guide appearance.
Bernini~\cite{liu2026bernini} combines a semantic plan for the edit with features from the source video to preserve fine details.
In proxy synthesis, the goal is to remove surface texture and lighting effects while preserving object boundaries, relative motion, and camera trajectories throughout the clip.

\subsection{Paired Data for Generative World Rendering}
Game engines can record camera and object states alongside RGB frames, yielding aligned training pairs from a single simulation~\cite{chen2026cwm,wang2026cwm2}. This requires access to the underlying scene state at capture time.
For real footage, ProxyVerse-15K~\cite{gong2026proxyverse} uses measured or estimated camera poses to fit geometric primitives and articulated human models to a scene. The resulting 3D representation supports edits to individual objects and rendering from new viewpoints.
To train our renderer, we need only the proxy views along the original camera path. \method{} predicts these frames directly from real footage or gameplay recordings without camera metadata or access to the game engine.

%% file: sections/03_method.tex
\section{Method: \texorpdfstring{\method{}}{ProxyAnything}}
\label{sec:method}

\subsection{A Shared Visual Interface for Video and Code}
\label{sec:method_formulation}
Our formulation disentangles scene dynamics from appearance: a flat-shaded proxy specifies geometry and motion, while the first RGB frame supplies texture and lighting.

For an RGB video $V=(I_0,\ldots,I_{T-1})$ and a scene program $C$, we map both modalities into this shared proxy space via
\begin{equation}
  P_{\mathrm{video}}=\mathcal F_\theta(V),\qquad
  P_{\mathrm{code}}=\mathcal R(C),
\end{equation}
where $\mathcal F_\theta$ is our V2P model and $\mathcal R$ is a Three.js renderer. During training, a neural renderer $\mathcal G(P,I_0)$ learns to reconstruct $V$ given $P_{\mathrm{video}}$; at inference, we can substitute $P_{\mathrm{code}}$ to control the same neural renderer with a program (\cref{fig:teaser}).

Since paired video--proxy supervision is unavailable, we build supervision for $\mathcal F_\theta$ in three stages (\cref{fig:pipeline}).

\subsection{Stage 1: Learning Proxy Appearance from Images}
\label{sec:method_stage1}
To keep proxy style consistent across views, we first ask a closed-source editor to simplify the first frame and then use its proxy as a style reference for the middle and last frames, while each RGB frame determines its own layout.

We next distill this editor into \texttt{H3-Image}~\cite{minimax2026image} with a rank-32 LoRA~\cite{hu2022lora}, sampling SpatialVID-HQ and games equally across 15,227 verified pairs. Once trained, the model requires only a single RGB frame at inference.

\begin{figure*}[t]
  \centering
  \resizebox{\textwidth}{!}{\input{figures/fig3_dataset.tex}}
  \caption{\textbf{Composition of \dataset{}.} Blue, green, and orange denote open-world, egocentric indoor, and driving data, respectively. Panel (c) shows the five most common scene types, grouping driving clips under Urban and egocentric clips under Indoor. In (d), darker purple indicates longer camera paths. All percentages are based on the full set of 208,067 pairs.}
  \label{fig:dataset_stats}
\end{figure*}
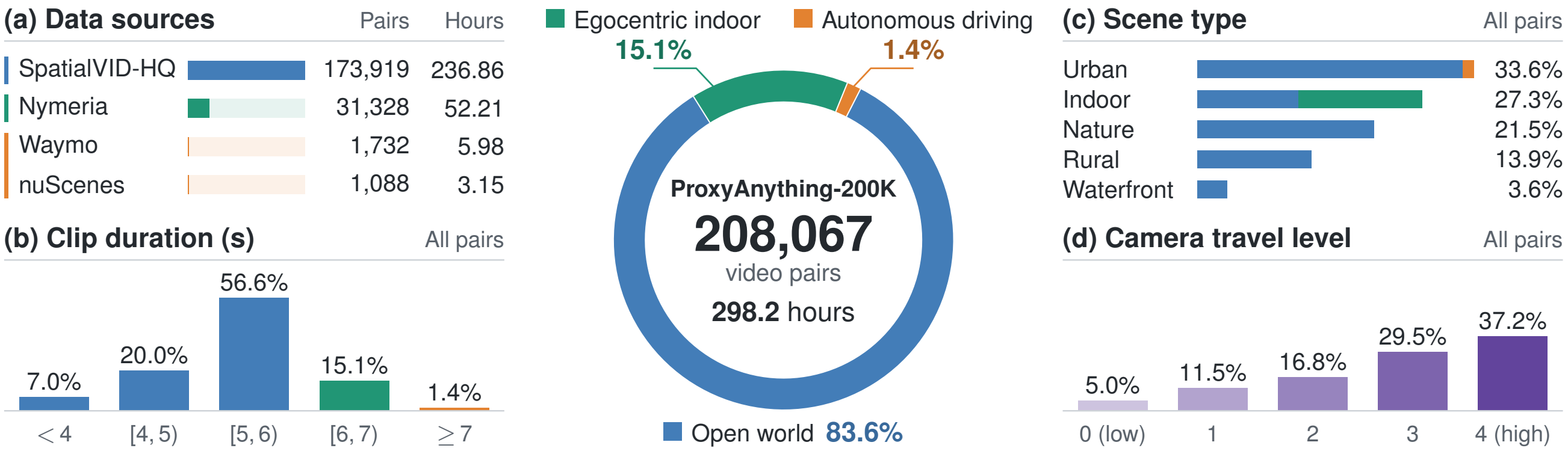

\subsection{Stage 2: From Keyframes to Video Supervision}
\label{sec:method_stage2}
\paragraph{Filling the gaps between keyframes.}
Three proxy keyframes anchor appearance but leave motion between them ambiguous. We estimate depth with Depth Anything~3~\cite{lin2025da3} and align scales across overlapping windows. Given log depth, the three proxies and a caption, frozen \texttt{H3-Union-v2}~\cite{pai2026union} generates 66,487 SpatialVID-HQ proxy videos with 40 denoising steps per clip.

\paragraph{Distinguishing artifacts from motion.}
Because the frozen generator can introduce temporal artifacts, we separate synthesis errors from genuine motion by tracking patches in the source with Lucas--Kanade flow~\cite{lucas1981registration} and discarding tracks that fail a forward--backward check. For each color, luminance, or edge discrepancy $d$, we measure excess change in the proxy along the same track,
\begin{equation}
  r=[d_P-0.75\,d_V]_+,\qquad [x]_+=\max(x,0),
\end{equation}
where $d_P$ and $d_V$ measure changes in the proxy and source, respectively. Thus, a color shift on a wall that stays uniform in the source contributes its full magnitude to $r$, whereas a shadow moving across that wall in the source reduces the residual.

Moreover, while adjacent frames reveal abrupt jumps, a slow color shift may take seconds to become visible. We therefore combine residuals at lags of 1, 8, 24, 48, and 72 frames with changes in DINOv3~\cite{simeoni2025dinov3} patch features, and train separate boosted trees for abrupt jumps and gradual drift using annotated development clips.

\paragraph{Selecting contiguous windows.}
Since a brief jump need not disqualify an entire clip, we allow one contiguous window $w_i$ per video $i$ with length in $\{0,39,56,73,90,107,124\}$, where zero skips the clip. Combining typical and peak artifact scores into a per-frame risk $R_i(w_i)$ (Appendix~\ref{app:impl}), we allocate more frames to stable clips by minimizing total risk under a global budget of $B$ frames:
\begin{equation}
  \min_{\{w_i\}}\sum_i |w_i| R_i(w_i)
  \quad\text{s.t.}\quad \sum_i |w_i|=B.
\end{equation}
To solve this objective, we keep the best window per length and video, tune a Lagrange multiplier to meet the budget, and refine the cutoff via dynamic programming. With a global budget of 15\%, the example in \cref{fig:pipeline} retains 90 of its 124 frames.

Overall, this selection yields 20,932 clips. In a separate audit of 100 videos, 1,150 of 1,188 retained frames are clean (96.80\%), while the filter rejects 98.14\% of defective frames---removing all 50 jumps and 93 of 95 drift events.

\subsection{Stage 3: Joint Image and Video Training}
\label{sec:method_stage3}
While filtered videos teach temporal consistency, they cover only real footage. After training on video, we therefore interleave video batches with image batches that include games, with both tasks updating a shared rank-32 LoRA in \texttt{H3-Ref2VA}~\cite{minimax2026h3} via flow matching~\cite{lipman2023flow}. Here, the condition $c$ consists of either an RGB image or the full video paired with its first proxy $p_0$. For target proxy latent $z$ and noise $\epsilon\sim\mathcal N(0,I)$, we set $z_t=(1-t)\epsilon+tz$ and minimize
\begin{equation}
  \mathcal L=\mathbb E\!\left[\|v_\theta(z_t,t,c)-(z-\epsilon)\|_2^2\right].
\end{equation}
Sharing these adapter weights lets game images guide video translation without requiring any paired game sequences.

\paragraph{Native eight-step inference.}
At test time, \texttt{H3-Image} supplies $p_0$, and we reduce the video sampler from 40 to 8 steps using only the learned task adapter. Notably, this native schedule outperforms the tested Turbo v1.1 configuration on seven of eight \spatialbench{} metrics (\cref{sec:exp_v2p}).

%% file: figures/fig3_dataset.tex
\begin{tikzpicture}[
  x=1cm,y=1cm,
  every node/.style={inner sep=0pt,outer sep=0pt,text=paperInk,
    font=\sffamily\fontsize{7.5}{9}\selectfont},
  head/.style={anchor=base west,font=\sffamily\fontsize{8.5}{10}\selectfont\bfseries},
  unitlabel/.style={anchor=base east,text=paperMuted,font=\sffamily\fontsize{7}{8}\selectfont},
  tick/.style={anchor=base,text=paperMuted,font=\sffamily\fontsize{7}{8}\selectfont},
  rule/.style={draw=paperRule,line width=0.45pt},
  domainlabel/.style={anchor=base,font=\sffamily\fontsize{7.5}{9}\selectfont},
  share/.style={anchor=base,font=\sffamily\fontsize{8.5}{10}\selectfont\bfseries},
  leader/.style={line width=0.52pt,line join=round}
]
\definecolor{openWorld}{HTML}{437DB8}
\definecolor{indoor}{HTML}{219675}
\definecolor{driving}{HTML}{E38230}
\definecolor{travel}{HTML}{62449C}
\newcommand{\domainkey}[1]{\textcolor{#1}{\rule[0.03em]{0.76em}{0.76em}}\hspace{0.40em}}

\node[head] at (0,4.59) {(a) Data sources};
\node[unitlabel] at (4.46,4.59) {Pairs};
\node[unitlabel] at (5.50,4.59) {Hours};
\draw[rule] (0,4.45) -- (5.50,4.45);
\foreach \src/\countK/\pairs/\hrs/\col/\y in {
  SpatialVID-HQ/173.919/{173,919}/236.86/openWorld/4.13,
  Nymeria/31.328/{31,328}/52.21/indoor/3.71,
  Waymo/1.732/{1,732}/5.98/driving/3.29,
  nuScenes/1.088/{1,088}/3.15/driving/2.87} {
  \node[anchor=west] at (0.16,\y) {\src};
  \fill[\col!11] (2.02,\y-0.104) rectangle ++(1.29,0.208);
  \fill[\col] (2.02,\y-0.104) rectangle ++({1.29*\countK/173.919},0.208);
  \node[anchor=east] at (4.46,\y) {\pairs};
  \node[anchor=east] at (5.50,\y) {\hrs};
}
\foreach \col/\lo/\hi in {openWorld/3.98/4.28,indoor/3.56/3.86,driving/2.72/3.44}
  \fill[\col] (0,\lo) rectangle (0.045,\hi);
\node[head] at (0,2.18) {(b) Clip duration (s)};
\node[unitlabel] at (5.50,2.18) {All pairs};
\draw[rule] (0,2.04) -- (5.50,2.04);

\newcommand{\pairbars}[2]{%
  \foreach \lab/\countK/\pct/\col [count=\idx from 0] in {#2} {
    \pgfmathsetmacro{\px}{0.55+1.10*\idx}
    \pgfmathsetmacro{\py}{0.38+2.20*\countK/#1}
    \fill[\col] (\px-0.382,0.38) rectangle (\px+0.382,\py);
    \node[anchor=base] at (\px,\py+0.082) {\pct\%};
    \node[tick] at (\px,0.045) {\lab};
  }
  \draw[rule] (0,0.38) -- (5.50,0.38);}
\pairbars{208.067}{
  {\textless\,4}/14.550/7.0/openWorld,{[4,\,5)}/41.544/20.0/openWorld,
  {[5,\,6)}/117.825/56.6/openWorld,{[6,\,7)}/31.328/15.1/indoor,
  {$\geq$\,7}/2.820/1.4/driving}

\begin{scope}[shift={(8.57,2.26)}]
  \def\outerR{1.865}
  \def\innerR{1.525}
  \pgfmathsetmacro{\endDrive}{63+360*(2.820/208.067)}
  \pgfmathsetmacro{\endIndoor}{63+360*(34.148/208.067)}
  \foreach \start/\stop/\col in {63/\endDrive/driving,
      \endDrive/\endIndoor/indoor,\endIndoor/423/openWorld} {
    \fill[\col] (\start:\outerR) arc (\start:\stop:\outerR)
      -- (\stop:\innerR) arc (\stop:\start:\innerR) -- cycle;
  }
  \foreach \sepa in {63,\endDrive,\endIndoor}
    \draw[white,line width=0.38pt] (\sepa:\innerR) -- (\sepa:\outerR);
  \node[anchor=base,font=\sffamily\fontsize{7.25}{9}\selectfont\bfseries]
    at (0,0.48) {ProxyAnything-200K};
  \node[anchor=base,font=\sffamily\fontsize{15.5}{17}\selectfont\bfseries]
    at (0,-0.12) {208,067};
  \node[anchor=base,text=paperMuted] at (0,-0.452) {video pairs};
  \node[anchor=base,font=\sffamily\fontsize{8.5}{10}\selectfont]
    at (0,-0.89) {\textbf{298.2} hours};
  \node[domainlabel] at (-1.43,2.33) {\domainkey{indoor}Egocentric indoor};
  \node[share,text=indoor!76!black] at (-1.43,1.99) {15.1\%};
  \draw[leader,indoor] (114.56:1.86) -- (-0.96,1.89) -- (-1.43,1.89);
  \node[domainlabel] at (1.43,2.33) {\domainkey{driving}Autonomous driving};
  \node[share,text=driving!72!black] at (1.43,1.99) {1.4\%};
  \draw[leader,driving] (65.44:1.86) -- (0.96,1.89) -- (1.43,1.89);
  \node[domainlabel] at (0,-2.215) {\domainkey{openWorld}Open world\enspace
    {\fontsize{8.5}{10}\selectfont\bfseries\color{openWorld!84!black}83.6\%}};
\end{scope}

\begin{scope}[xshift=11.64cm]
  \node[head] at (0,4.59) {(c) Scene type};
  \node[unitlabel] at (5.50,4.59) {All pairs};
  \draw[rule] (0,4.45) -- (5.50,4.45);
  \foreach \scene/\openK/\addedK/\col/\pct/\y in {
      Urban/67.183/2.820/driving/33.6/4.14,
      Indoor/25.561/31.328/indoor/27.3/3.81,
      Nature/44.762/0/openWorld/21.5/3.48,
      Rural/28.909/0/openWorld/13.9/3.15,
      Waterfront/7.496/0/openWorld/3.6/2.82} {
    \node[anchor=west] at (0,\y) {\scene};
    \pgfmathsetmacro{\splitX}{1.48+3.04*\openK/70.003}
    \fill[openWorld] (1.48,\y-0.097) rectangle (\splitX,\y+0.097);
    \ifdim\addedK pt>0pt
      \fill[\col] (\splitX,\y-0.097) rectangle ++({3.04*\addedK/70.003},0.194);
    \fi
    \node[anchor=east] at (5.50,\y) {\pct\%};
  }
  \node[head] at (0,2.18) {(d) Camera travel level};
  \node[unitlabel] at (5.50,2.18) {All pairs};
  \draw[rule] (0,2.04) -- (5.50,2.04);
  \pairbars{208.067}{
    {0 (low)}/10.409/5.0/travel!32,1/23.850/11.5/travel!49,
    2/35.054/16.8/travel!66,3/61.321/29.5/travel!83,
    {4 (high)}/77.433/37.2/travel}
\end{scope}
\end{tikzpicture}%

%% file: tables/tab1_v2p.tex
\begin{table*}[!t]
  \caption{\textbf{V2P results on \gamebench{} and \spatialbench{}.} IoU and Rec.@50 are style-weighted percentages. Warp is in units of $10^{-2}$. Style measures alignment to the first proxy frame. Bold marks the best value per metric on each benchmark.}
  \label{tab:v2p_main}
  \centering
  \newcommand{\sampair}[2]{\makebox[2.35em][r]{#1}\makebox[0.8em][c]{/}\makebox[2.35em][r]{#2}}
  \setlength{\tabcolsep}{2.75pt}
  \renewcommand{\arraystretch}{1.09}
  \footnotesize
  \resizebox{\textwidth}{!}{%
    \begin{tabular}{@{}llccccccc>{\columncolor{scorebg}\color{scoreink}}c}
        \toprule
        Benchmark & Method & Rot.\ ($^\circ$) $\downarrow$ & IoU / Rec.@50 $\uparrow$ & FID $\downarrow$ & Warp $\downarrow$ & Style $\uparrow$ & Jump (\%) $\downarrow$ & Drift $\downarrow$ & \cellcolor{scoreink}\textcolor{white}{\textbf{Avg. Rank} $\downarrow$} \\
        \midrule
        \multirow{8}{*}{\gamebench{}}
          & Wan2.2 & 8.817 & \sampair{14.78}{17.74} & 148.73 & 2.088 & 79.67 & 5.417 & 1.910 & 6.000 \\
          & H3-Ref2VA (Base) & 10.403 & \sampair{18.88}{22.38} & 125.73 & 2.861 & 78.98 & 3.854 & 1.721 & 5.750 \\
          & Lucy-Edit 1.1 Dev & 8.044 & \sampair{1.13}{1.36} & 197.85 & 1.898 & 71.08 & 0.893 & 2.246 & 5.875 \\
          & Ditto & 8.399 & \sampair{28.43}{34.06} & 136.50 & \textbf{1.416} & 67.81 & 2.709 & 0.709 & 4.000 \\
          & Bernini & 11.440 & \sampair{25.76}{29.97} & 102.62 & 2.940 & 71.61 & 9.786 & 1.694 & 5.500 \\
          & Init V2P & 12.482 & \sampair{23.66}{26.42} & 107.14 & 3.225 & 81.18 & 3.595 & 1.399 & 5.250 \\
          \cmidrule{2-10}
          & \textbf{ProxyAnything (40-step)} & 7.659 & \sampair{\textbf{28.76}}{34.29} & \textbf{100.77} & 2.192 & 86.05 & 0.617 & 0.584 & 2.125 \\
          & \textbf{ProxyAnything (Native 8-step)} & \textbf{7.315} & \sampair{28.71}{\textbf{34.37}} & 102.57 & 2.019 & \textbf{86.74} & \textbf{0.443} & \textbf{0.539} & \textbf{1.500} \\
        \midrule
        \multirow{8}{*}{\spatialbench{}}
          & Wan2.2 & \textbf{0.773} & \sampair{11.39}{13.42} & 161.35 & 1.264 & 75.38 & 3.365 & 1.353 & 5.375 \\
          & H3-Ref2VA (Base) & 1.573 & \sampair{11.61}{12.59} & 149.21 & 1.507 & 75.28 & 2.938 & 1.016 & 6.250 \\
          & Lucy-Edit 1.1 Dev & 0.905 & \sampair{0.16}{0.18} & 192.37 & 1.311 & 67.21 & 0.159 & 0.964 & 5.750 \\
          & Ditto & 1.115 & \sampair{22.72}{26.08} & 144.76 & \textbf{1.137} & 65.42 & 1.523 & 0.848 & 4.500 \\
          & Bernini & 1.777 & \sampair{24.04}{26.22} & \textbf{122.85} & 1.549 & 75.27 & 4.711 & 1.536 & 5.875 \\
          & Init V2P & 1.404 & \sampair{24.67}{27.64} & 125.47 & 1.505 & 79.07 & 2.220 & 0.938 & 4.125 \\
          \cmidrule{2-10}
          & \textbf{ProxyAnything (40-step)} & 0.922 & \sampair{\textbf{26.22}}{\textbf{29.49}} & 125.13 & 1.264 & 84.18 & 0.107 & \textbf{0.645} & \textbf{2.000} \\
          & \textbf{ProxyAnything (Native 8-step)} & 0.916 & \sampair{26.17}{29.40} & 125.56 & 1.217 & \textbf{84.82} & \textbf{0.106} & 0.661 & 2.125 \\
        \bottomrule
    \end{tabular}%
  }
\end{table*}

%% file: sections/04_dataset.tex
\section{The \texorpdfstring{\dataset{}}{ProxyAnything-200K} Dataset}
\label{sec:dataset}

\subsection{Paired Supervision for Neural Rendering}
\label{sec:dataset_scale}
In \dataset{}, each example aligns a real video with a low-poly proxy over the same interval: the proxy and first RGB frame condition the neural renderer, while the RGB sequence provides its target. Overall, \dataset{} contains \textbf{208,067 video pairs}, yielding \textbf{23,634,252 aligned frame pairs} spanning 298.2~hours at native frame rates.

Specifically, native eight-step synthesis contributes 151,973 pairs, while we reuse an additional 56,094 pairs from the 40-step generator. Recall that in V2P, any jump in the proxy becomes part of the training target, so we use the strict 15\% frame budget of \cref{sec:method_stage2}. By contrast, in P2V, the proxy only guides reconstruction while the original RGB video remains the target; we therefore apply an 80\% frame budget to the same pool of initial videos to cover more scenes. Combined, our collection provides about 14 times as many pairs as ProxyVerse-15K~\cite{gong2026proxyverse} (14,923 pairs).

\subsection{Scene and Camera Motion Coverage}
\label{sec:dataset_stats}
\dataset{} integrates four complementary video sources. SpatialVID-HQ~\cite{wang2025spatialvid} provides 173,919 pairs (236.9~h) across cities, rural areas, and natural landscapes. Nymeria~\cite{ma2024nymeria} adds 31,328 first-person clips (52.2~h), more than doubling the number of indoor examples, while Waymo~\cite{sun2020waymo} and nuScenes~\cite{caesar2020nuscenes} add 2,820 driving clips (9.1~h). Notably, although driving accounts for only 1.4\% of pairs, it supplies every sequence lasting at least seven seconds (\cref{fig:dataset_stats}).

Urban and indoor scenes account for 33.6\% and 27.3\% of pairs. We retain SpatialVID-HQ camera travel labels. For the other sources we sum distances between successive camera positions in each clip using ProxyVerse-15K poses~\cite{gong2026proxyverse} and apply the same thresholds (0.08, 0.28, 0.92, 2.41~m). The top two bins contain 66.7\% of pairs. These bins are approximate because SpatialVID-HQ labels can span more than the retained interval.

\subsection{Generation Cost and Data Release}
\label{sec:dataset_release}
We estimate the cost of reproducing the retained pairs from mean generation times for comparable batches on \mbox{PPU-ZW810E} devices. Videos account for about 35,200 accelerator-hours and conditioning images for 3,500, or roughly \textbf{39,000 accelerator-hours} in total, excluding model training, filtering, and failed attempts.

Where licenses permit, we plan to share only our proxy videos and a CSV of source IDs and frame ranges. Users obtain RGB footage from its providers. Splitting by source ID keeps related proxies together.

%% file: sections/05_experiments.tex
\section{Experiments}
\label{sec:experiments}

Our experiments address three core questions: how much scene structure survives the conversion to a low-poly proxy video, how well a neural renderer can reconstruct the original footage from that proxy, and whether the same renderer can follow an executable scene program at test time.

\subsection{Video-to-Proxy Synthesis}
\label{sec:exp_v2p}

\paragraph{Experimental setup.}
We use 100 clips from SpatialVID-HQ (\spatialbench{}, 24\,fps) and one per game from 100 games (\gamebench{}, 20\,fps). All clips span 124 frames. Neither benchmark overlaps the real videos used in Stage~3 (Appendix~\ref{app:game100}).

We compare against Wan2.2~\cite{wan2025}, H3-Ref2VA (Base)~\cite{minimax2026h3}, Lucy-Edit 1.1 Dev~\cite{decart2025lucyedit}, the Ditto baseline~\cite{bai2025ditto}, Bernini~\cite{liu2026bernini}, and the frozen generator from \cref{sec:method_stage2} (Init V2P).

Our evaluation covers four aspects: geometry (camera rotation), object preservation (IoU and recall), appearance (FID and first-frame style alignment), and temporal consistency (Warp, Jump, and Drift). Because copying the input would preserve every object while retaining the very textures we aim to remove, we weight object scores by how closely each frame matches the proxy style. We then average ranks over the eight metrics within each benchmark (Appendix~\ref{app:v2p_metrics}).

\begin{table}[t]
  \caption{\textbf{V2P ablations on \spatialbench{}.} Score averages eight metrics normalized across all five variants (\cref{tab:app_v2p_ablation}). Bold marks the best value within each step count.}
  \label{tab:v2p_ablation}
  \centering
  \footnotesize
  \setlength{\tabcolsep}{2.9pt}
  \renewcommand{\arraystretch}{1.12}
  \resizebox{\columnwidth}{!}{%
    \begin{tabular}{@{}lccccc>{\columncolor{scorebg}\color{scoreink}}c}
      \toprule
      Variant & Steps & IoU (\%) $\uparrow$ & FID $\downarrow$ & Jump (\%) $\downarrow$ & Drift $\downarrow$ & \cellcolor{scoreink}\textcolor{white}{\textbf{Score} $\uparrow$} \\
      \midrule
      Video-Only & 40 & 25.65 & 126.30 & 0.114 & 0.728 & 96.49 \\
      Image-Only & 40 & 25.84 & \textbf{124.04} & 0.168 & 0.842 & 87.89 \\
      \textbf{Joint} & 40 & \textbf{26.22} & 125.13 & \textbf{0.107} & \textbf{0.645} & \textbf{98.93} \\
      \midrule
      Joint + Turbo v1.1 & 8 & 23.62 & \textbf{125.27} & 0.143 & 0.844 & 88.11 \\
      \textbf{Joint (Native)} & 8 & \textbf{26.17} & 125.56 & \textbf{0.106} & \textbf{0.661} & \textbf{99.23} \\
      \bottomrule
    \end{tabular}%
  }
\end{table}

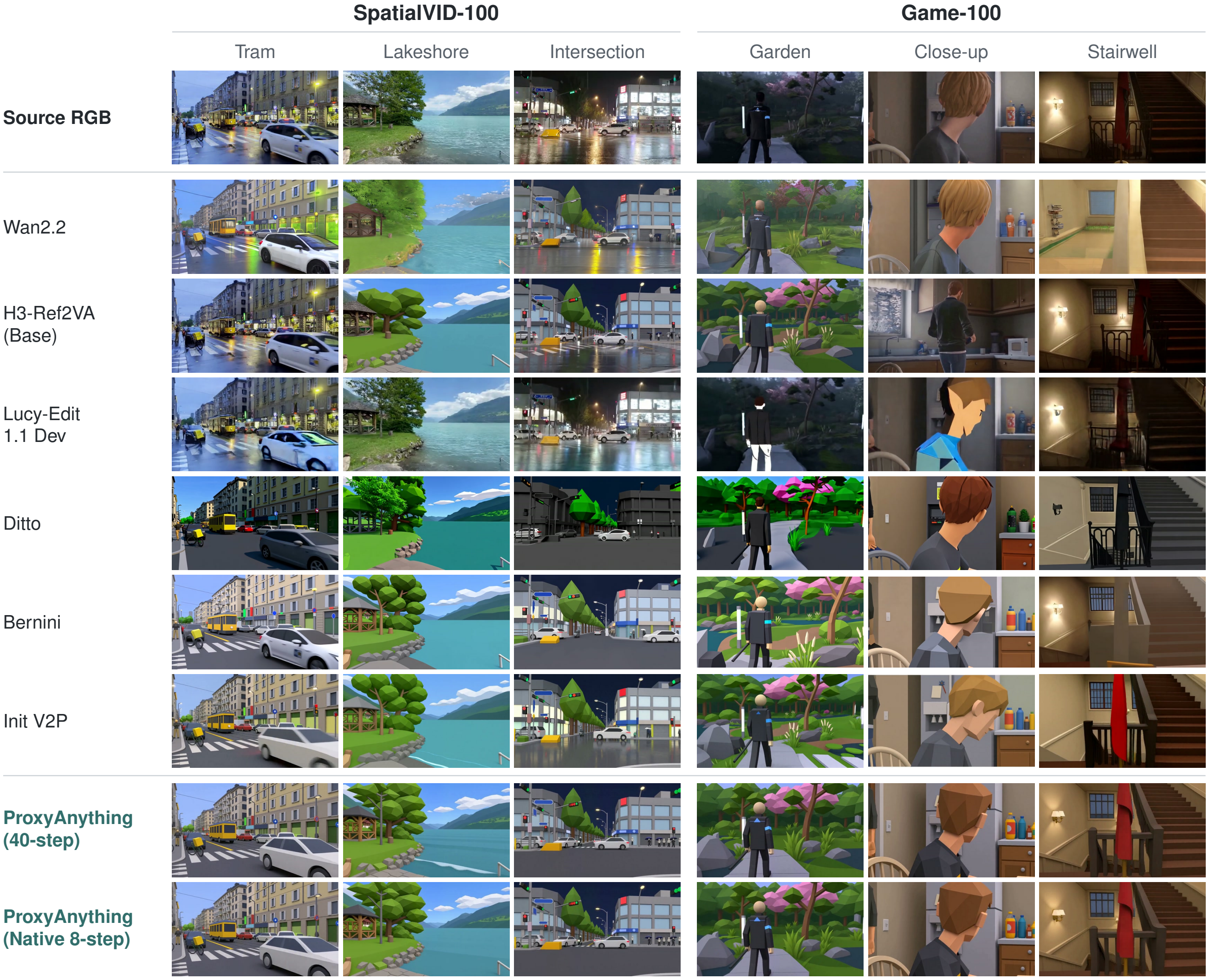
\begin{figure*}[t]
  \centering
  \resizebox{\textwidth}{!}{\input{figures/fig4_v2p.tex}}
  \caption{\textbf{Video-to-proxy synthesis on selected clips from both benchmarks.} Each column shows the same frame ($t=96$) of the input and all eight methods in \cref{tab:v2p_main}. Both \method{} variants use the source video and the first proxy frame.}
  \label{fig:v2p_examples}
\end{figure*}

\paragraph{Main results.}
\method{} achieves the best average rank on both benchmarks (\cref{tab:v2p_main}), with the 40-step model leading on \spatialbench{} and native eight-step inference leading on \gamebench{}. On real footage, the clearest gain over Init V2P is temporal stability: at 40 steps, Jump drops from 2.220\% to 0.107\% and Drift from 0.938 to 0.645. The model also leads on both object metrics, surpassing Bernini---the method with the lowest FID---by 2.18 points in IoU and 3.27 points in recall.

Crucially, the model transfers to gameplay even though it sees game scenes only as still images during training. On \gamebench{}, native eight-step inference ranks first on five of eight metrics; in particular, Jump falls from 3.595\% for Init V2P to 0.443\% and Drift from 1.399 to 0.539. Although Ditto has the lowest warping error on both benchmarks and comparable object scores on games---where the paired intervals for the IoU and recall differences between our eight-step model and Ditto both span zero (Appendix~\ref{app:v2p_scores})---its low warping error masks isolated discontinuities.

\input{tables/tab3_core150}

Specifically, because Warp averages errors over 123 frame transitions, one discontinuity has little effect on the mean, whereas Jump measures the worst transition in regions where the source is stable. Consequently, on \gamebench{}, Ditto's Jump is over six times that of our eight-step model despite its lower Warp.

Qualitatively, \cref{fig:v2p_examples} illustrates the distinction between preserving layout and copying appearance. At the intersection, both \method{} variants retain the position of the crossing car while removing reflections on the wet road, whereas Bernini shifts the car to the right and Init V2P retains the reflections. Similarly, in the game stairwell, both variants preserve the wall lamp and the banner in front of the railing.

\paragraph{Joint image and video training.}
Single-frame quality can mask temporal errors: at 40 steps, Image-Only has the best FID but the most drift (\cref{tab:v2p_ablation}), whereas Video-Only minimizes rotation and warping errors. Combining both modalities, Joint leads on IoU, recall, and style alignment while reducing Drift from 0.842 (Image-Only) and 0.728 (Video-Only) to 0.645. Note that Joint uses the same video batches as Video-Only while adding 500 image updates, so training budgets differ (Appendix~\ref{app:v2p_full}).

\paragraph{Native few-step inference.}
With one-fifth as many denoising steps, native eight-step sampling matches 40 steps to within 0.1 percentage points on IoU and recall on both benchmarks. At eight steps on \spatialbench{}, native sampling leads Turbo v1.1 on seven of eight metrics, with Turbo achieving only a slightly lower FID. While we match task weights, clips, and first-frame proxies, operating resolutions differ ($1024\times576$ for native vs.\ $1344\times768$ for Turbo), so we cannot isolate the adapter effect.

\begin{figure}[t]
  \centering
  \resizebox{\columnwidth}{!}{\input{figures/fig5_training.tex}}
  \caption{\textbf{Training dynamics on Core150.} Each panel shows 21 evaluations and the change from the first to the last. Dashed lines mark the switch to batches of 32 pairs.}
  \label{fig:training_progress}
\end{figure}
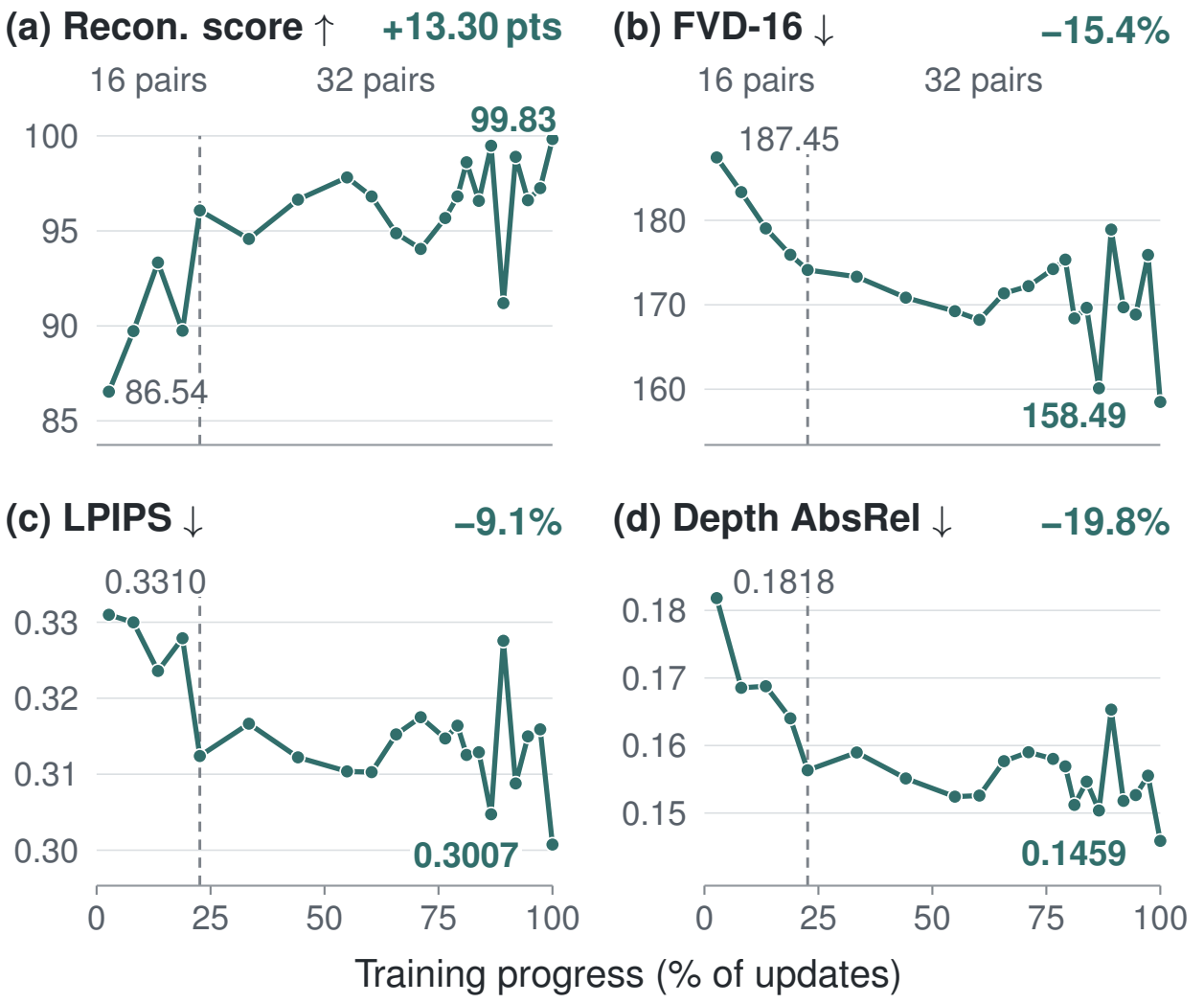

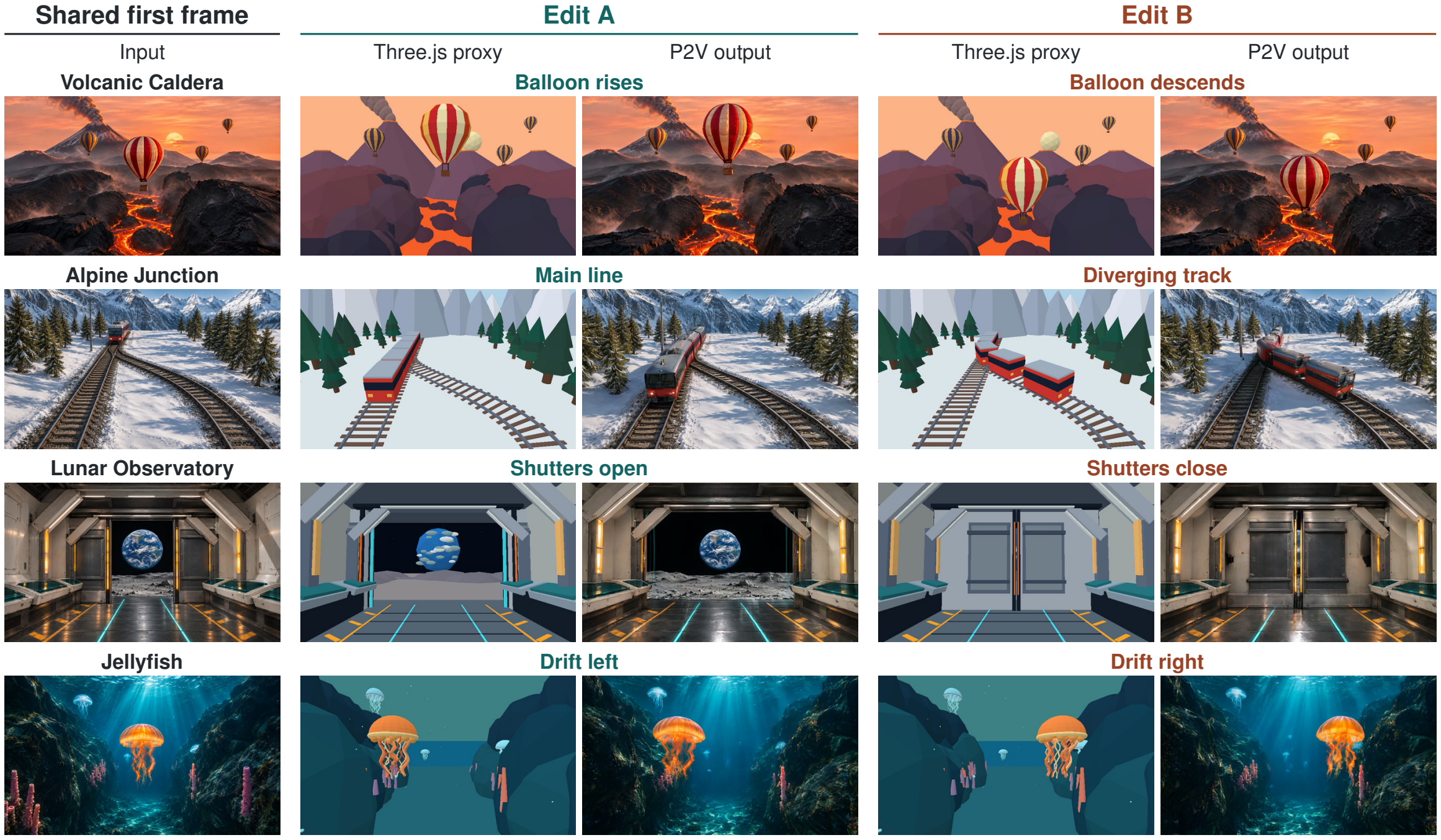
\begin{figure*}[t]
  \centering
  \resizebox{0.89\textwidth}{!}{\input{figures/fig6_threejs_events.tex}}
  \caption{\textbf{Single-parameter edits in unseen Three.js scenes.} In each row, edits A and B share the same first frame, camera path, prompt, and seed. We change one scene parameter and show each proxy and its P2V output at frame 103 (4.29~s).}
  \label{fig:threejs_events}
\end{figure*}

\subsection{Downstream Video Reconstruction}
\label{sec:exp_p2v}

Because a proxy can look convincing yet omit details needed to recover the original video, we compare against ProxyVerse~\cite{gong2026proxyverse} on Core150, comprising 60 driving, 50 indoor, and 40 outdoor windows. Both systems predict proxies from each 49-frame window and share the first RGB frame, which we exclude from evaluation (Appendix~\ref{app:core150_domains}).

\paragraph{End-to-end reconstruction.}
We first evaluate each system paired with its own renderer, training a ControlNet on \dataset{} with a frozen Wan2.2-TI2V-5B backbone. Our system improves all six metrics of appearance (LPIPS, PSNR, SSIM) and geometry (rotation, trajectory, and depth errors) on average (\cref{tab:p2v_core150}): depth AbsRel falls by \textbf{45.3\%}, FVD-16 by \textbf{30.9\%} relative to ProxyVerse, and LPIPS drops from 0.3773 to 0.3007.

\paragraph{Isolating the effect of the proxy.}
To decouple proxy quality from renderer capacity, we next fix H3-Ref2VA, the first frame, prompt, and seed. Changing only the predicted proxy still improves all six metrics, reducing depth AbsRel by 37.1\%; moreover, the paired 95\% intervals favor \method{} on all six in both settings (\cref{tab:core150_paired}).

By contrast, FVD-16---which compares the distribution of generated clips with that of the reference set---improves only end to end: with a fixed renderer, it rises by 17.36, with a paired interval spanning zero. Thus, the proxy alone improves agreement with individual reference videos, while the evidence for a distributional improvement comes from the full system.

\paragraph{Results by domain.}
In both settings, our method leads on all six metrics indoors and outdoors (\cref{tab:app_core150}), though the depth gains vary substantially by domain: with the renderer fixed, AbsRel falls from 0.5005 to 0.2198 outdoors and from 0.2703 to 0.2374 on driving clips. In driving scenes, the gains in depth and relative trajectory accuracy persist in both settings, whereas ProxyVerse consistently achieves higher PSNR and SSIM.

\paragraph{Training dynamics.}
From the first evaluation to the last, the reconstruction score rises from 86.54 to 99.83 (\cref{fig:training_progress}). Although the curves fluctuate late in training, LPIPS, \mbox{FVD-16}, and depth AbsRel all reach their minima at the final update (Appendix~\ref{app:core150_domains}). Because the data mix and batch size change together, however, these curves cannot isolate the contribution of dataset size.

\subsection{Zero-Shot Transfer to Code World Models}
\label{sec:exp_threejs}
\input{tables/tab4_threejs}

To test transfer from footage to code, we replace inferred proxies with Three.js renderings without retraining the model. In \cref{fig:threejs_events}, for instance, toggling a switch reroutes the train while the first frame and camera path stay fixed.

\paragraph{Control fidelity.}
We adapt 50 scenes from WBench~\cite{ying2026wbench} and test two edits per scene with three seeds. Wan2.2-TI2V-5B receives timed text instructions, whereas our renderer receives proxies. Because training also differs, we compare the systems as a whole (Appendix~\ref{app:qualitative}).

For the 20 navigation scenes, we recover camera poses with Pi3X~\cite{wang2025pi3}. Our renderer follows the scripted direction in 119 of 120 clips versus 32 for Wan2.2, with lower rotation error and relative ATE (\cref{tab:threejs_control}).

In the other 30 scenes, a vision-language model identifies the visible outcome, such as which car the camera follows. Semantic accuracy improves by 15.8 percentage points (95\% CI 7.2--24.4), mainly on perspective switches and subject actions. For event edits, however, the interval spans zero ($+3.9$ points, 95\% CI $-7.8$ to $15.0$).

%% file: figures/fig4_v2p.tex
\begin{tikzpicture}[
  x=1cm,y=1cm,
  every node/.style={inner sep=0pt,outer sep=0pt,text=paperInk,
                     font=\sffamily\fontsize{7.5}{9}\selectfont},
  title/.style={anchor=base,font=\sffamily\fontsize{8.5}{10}\selectfont\bfseries},
  scene/.style={anchor=base,text=paperMuted},
  methodname/.style={anchor=west,align=left},
  ours/.style={methodname,text=paperTeal,font=\sffamily\fontsize{7.5}{9}\selectfont\bfseries},
  rule/.style={draw=paperRule,line width=0.45pt}
]
\node[title] at (6.035,13.68) {\spatialbench{}};
\node[title] at (13.525,13.68) {\gamebench{}};
\draw[rule] (2.41,13.51) -- (9.66,13.51);
\draw[rule] (9.90,13.51) -- (17.15,13.51);
\foreach \x/\scene in {3.595/Tram,6.035/Lakeshore,8.475/Intersection,
                         11.085/Garden,13.525/Close-up,15.965/Stairwell} {
  \node[scene] at (\x,13.14) {\scene};
}
\newcommand{\vprow}[2]{%
  \foreach \x/\example in {3.595/tram,6.035/lake,8.475/intersection,
                            11.085/garden,13.525/closeup,15.965/stairs} {
    \node at (\x,#2) {\includegraphics[width=2.37cm]{figures/fig4_assets/\example_#1.jpg}};
  }}
\node[methodname] at (0,12.29) {\textbf{Source RGB}};
\vprow{rgb}{12.29}
\draw[rule] (0,11.51) -- (17.15,11.51);
\node[methodname] at (0,10.73) {Wan2.2};
\vprow{wan}{10.73}
\node[methodname] at (0,9.32) {H3-Ref2VA\\(Base)};
\vprow{h3}{9.32}
\node[methodname] at (0,7.91) {Lucy-Edit\\1.1 Dev};
\vprow{lucy}{7.91}
\node[methodname] at (0,6.50) {Ditto};
\vprow{ditto}{6.50}
\node[methodname] at (0,5.09) {Bernini};
\vprow{bernini}{5.09}
\node[methodname] at (0,3.68) {Init V2P};
\vprow{init}{3.68}
\draw[rule] (0,2.90) -- (17.15,2.90);
\node[ours] at (0,2.12) {ProxyAnything\\(40-step)};
\vprow{joint40}{2.12}
\node[ours] at (0,0.71) {ProxyAnything\\(Native 8-step)};
\vprow{native8}{0.71}
\end{tikzpicture}%

%% file: tables/tab3_core150.tex
\begin{table*}[!t]
  \caption{\textbf{Core150 reconstruction from predicted proxies.} Each system uses its own renderer end to end. With H3-Ref2VA we vary only the proxy. Bold marks the better value in each pair. Dyn.\ reports the fraction of clips with motion.}
  \label{tab:p2v_core150}
  \centering
  \footnotesize
  \setlength{\tabcolsep}{3.5pt}
  \renewcommand{\arraystretch}{1.14}
  \resizebox{\textwidth}{!}{%
    \begin{tabular}{@{}ll*{10}{c}@{}}
      \toprule
      Setting & Proxy source & LPIPS $\downarrow$ & Rot.\ ($^\circ$) $\downarrow$ & Rel.\ ATE $\downarrow$ & AbsRel $\downarrow$ & PSNR $\uparrow$ & SSIM $\uparrow$ & Subj.\ $\uparrow$ & ImgQ $\uparrow$ & Dyn.\ (\%) & FVD-16 $\downarrow$ \\
      \midrule
      \multirow{2}{*}{End-to-end} & ProxyVerse & 0.3773 & 3.85 & 0.07036 & 0.2666 & 17.77 & 0.5902 & 89.01 & 52.21 & 84.67 & 229.29 \\
       & \textbf{ProxyAnything} & \textbf{0.3007} & \textbf{2.46} & \textbf{0.04050} & \textbf{0.1459} & \textbf{19.00} & \textbf{0.6098} & \textbf{90.19} & \textbf{54.89} & 94.00 & \textbf{158.49} \\
      \midrule
      \multirow{2}{*}{H3-Ref2VA} & ProxyVerse & 0.4962 & 10.48 & 0.06891 & 0.3655 & 15.05 & 0.5050 & 91.17 & 55.23 & 97.33 & \textbf{314.62} \\
       & \textbf{ProxyAnything} & \textbf{0.4233} & \textbf{7.26} & \textbf{0.05889} & \textbf{0.2300} & \textbf{16.28} & \textbf{0.5264} & \textbf{92.17} & \textbf{59.83} & 97.33 & 331.98 \\
      \bottomrule
    \end{tabular}%
  }
\end{table*}

%% file: figures/fig5_training.tex
\begin{tikzpicture}[x=1pt,y=1pt,inner sep=0pt,outer sep=0pt,
    every node/.style={font=\sffamily\fontsize{6.6}{7.2}\selectfont,text=paperInk},
    heading/.style={anchor=west,font=\sffamily\bfseries\fontsize{7.5}{8}\selectfont},
    gain/.style={anchor=east,font=\sffamily\bfseries\fontsize{7.5}{8}\selectfont,text=paperTeal},
    tick/.style={text=paperMuted},
    gridline/.style={draw=paperRule!72,line width=0.3pt},
    series/.style={draw=paperTeal,line width=1.0pt,line join=round,line cap=round},
    value/.style={fill=white,inner sep=0.6pt,text=paperMuted},
    final/.style={value,text=paperTeal,font=\sffamily\bfseries\fontsize{6.8}{7}\selectfont}]
  \def\observations{%
    2.69165/86.536535/187.449534/330.981238/181.819427,%
    8.07494/89.726232/183.344236/329.985699/168.544743,%
    13.45823/93.334443/179.044689/323.589534/168.774451,%
    18.84152/89.746743/175.921738/327.890950/164.021896,%
    22.64212/96.075353/174.124033/312.395899/156.339464,%
    33.40870/94.576886/173.319979/316.647105/158.969093,%
    44.17528/96.646308/170.842824/312.219492/155.121944,%
    54.94186/97.814233/169.243588/310.373320/152.428148,%
    60.32515/96.813144/168.215277/310.274105/152.588633,%
    65.70844/94.875330/171.358807/315.238739/157.684207,%
    71.09173/94.050451/172.208356/317.501184/159.011372,%
    76.47502/95.676751/174.232887/314.706542/158.019169,%
    79.16667/96.815650/175.348897/316.388620/156.910008,%
    81.15848/98.611287/168.389056/312.538666/151.208700,%
    83.85013/96.581309/169.641722/312.891469/154.650546,%
    86.54177/99.480908/160.110426/304.730077/150.378682,%
    89.23342/91.197814/178.907477/327.558166/165.313526,%
    91.92506/98.898497/169.703471/308.786584/151.805922,%
    94.61671/96.615439/168.846261/314.979200/152.665486,%
    97.30835/97.250609/175.900155/315.903814/155.533769,%
    100.00000/99.833366/158.491017/300.745496/145.882258%
  }
  \def\switchx{0.9*22.64212}
  \newcommand{\metricdir}[1]{{\fontsize{10}{11}\selectfont$\scriptstyle#1$}}
  \newcommand{\axes}[4]{%
    \node[heading] at (-18,#1) {#2};
    \node[gain] at (92,#1) {#3};
    \foreach \height/\labeltext in {#4} {
      \draw[gridline] (0,\height)--(90,\height);
      \node[tick,anchor=east] at (-3.5,\height) {\labeltext};
    }
    \draw[paperMuted!78,dash pattern=on 2pt off 1.55pt,line width=0.55pt]
      ({\switchx},-1)--({\switchx},60);
    \draw[paperMuted!65,line width=0.4pt] (0,-1)--(90,-1);
  }
  \foreach \origin in {0,120} {
    \begin{scope}[xshift=\origin pt]
      \node[tick] at (10.19,157.5) {16 pairs};
      \node[tick] at (55.19,157.5) {32 pairs};
      \foreach \xval in {0,25,50,75,100} {
        \draw[paperMuted!75,line width=0.4pt] ({0.9*\xval},-1)--++(0,-1.8);
        \node[tick,anchor=north] at ({0.9*\xval},-5) {\xval};
      }
    \end{scope}
  }
  \node[font=\sffamily\fontsize{7.5}{8}\selectfont] at (105,-19) {Training progress (\% of updates)};

  \begin{scope}[yshift=87pt]
    \axes{81}{(a) Recon. score \metricdir{\uparrow}}{+13.30\,pts}{3.75/85,22.5/90,41.25/95,60/100}
  \end{scope}
  \begin{scope}[xshift=120pt,yshift=87pt]
    \axes{81}{(b) FVD-16 \metricdir{\downarrow}}{\textminus15.4\%}{10/160,26.6667/170,43.3333/180}
  \end{scope}
  \axes{71}{(c) LPIPS \metricdir{\downarrow}}{\textminus9.1\%}{6/0.30,21/0.31,36/0.32,51/0.33}
  \begin{scope}[xshift=120pt]
    \axes{71}{(d) Depth AbsRel \metricdir{\downarrow}}{\textminus19.8\%}{13.3333/0.15,26.6667/0.16,40/0.17,53.3333/0.18}
  \end{scope}

  \foreach \pct/\recon/\fvd/\lpips/\depthval [count=\i] in \observations {
    \coordinate (s\i) at ({0.9*\pct},{87+3.75*(\recon-84)});
    \coordinate (f\i) at ({120+0.9*\pct},{87+1.66667*(\fvd-154)});
    \coordinate (l\i) at ({0.9*\pct},{1.5*(\lpips-296)});
    \coordinate (d\i) at ({120+0.9*\pct},{1.33333*(\depthval-140)});
  }
  \foreach \metric in {s,f,l,d} {
    \draw[series] (\metric1) \foreach \i in {2,...,21} {--(\metric\i)};
    \foreach \i in {1,...,21} {
      \filldraw[fill=paperTeal,draw=white,line width=0.32pt] (\metric\i) circle (1.36pt);
    }
  }
  \node[value,anchor=west] at (5,96.5) {86.54};
  \node[final,anchor=east] at (91.5,150.3) {99.83};
  \node[value,anchor=west] at (126,146.5) {187.45};
  \node[final,anchor=east] at (204,91.8) {158.49};
  \node[value,anchor=west] at (1,59) {0.3310};
  \node[final,anchor=east] at (84,5.0) {0.3007};
  \node[value,anchor=west] at (125,59.0) {0.1818};
  \node[final,anchor=east] at (204,5.5) {0.1459};
\end{tikzpicture}

%% file: figures/fig6_threejs_events.tex
\begin{tikzpicture}[
  x=1cm,y=-1cm,
  every node/.style={inner sep=0pt,outer sep=0pt,text=paperInk,
    font=\sffamily\fontsize{7}{8}\selectfont},
  aligned/.style={text height=1.5ex,text depth=0.3ex},
  group/.style={aligned,font=\sffamily\fontsize{8.5}{10}\selectfont\bfseries},
  rowlabel/.style={aligned,font=\sffamily\fontsize{7}{8}\selectfont\bfseries},
  cell/.style={anchor=north west}
]
  \definecolor{editA}{HTML}{136563}
  \definecolor{editB}{HTML}{9A4327}
  \path[use as bounding box] (0,0) rectangle (17.15,9.98);
  \foreach \leftx/\rightx/\titletext/\shadecolor in {
    0/3.30/{Shared first frame}/paperInk,
    3.545/10.225/{Edit A}/editA,
    10.470/17.15/{Edit B}/editB} {
    \node[group,text=\shadecolor] at ({(\leftx+\rightx)/2},0.162) {\titletext};
    \draw[\shadecolor,line width=0.66pt] (\leftx,0.38) -- (\rightx,0.38);
  }
  \foreach \x/\columnname in {
    1.65/Input,5.195/{Three.js proxy},8.575/{P2V output},
    12.12/{Three.js proxy},15.50/{P2V output}}
    \node[aligned] at (\x,0.584) {\columnname};
  \foreach \sceneid/\namefield/\actiona/\actionb [count=\idx from 0] in {
    caldera/{Volcanic Caldera}/{Balloon rises}/{Balloon descends},
    switch/{Alpine Junction}/{Main line}/{Diverging track},
    orbit/{Lunar Observatory}/{Shutters open}/{Shutters close},
    abyss/{Jellyfish}/{Drift left}/{Drift right}} {
    \pgfmathsetmacro{\yt}{0.945+2.315*\idx}
    \node[rowlabel] at (1.65,\yt) {\namefield};
    \node[rowlabel,text=editA] at (6.885,\yt) {\actiona};
    \node[rowlabel,text=editB] at (13.81,\yt) {\actionb};
    \foreach \x/\field in {
      0/input,3.545/a_proxy,6.925/a_output,10.47/b_proxy,13.85/b_output}
      \node[cell] at (\x,{\yt+0.184}) {
        \includegraphics[width=3.30cm]{figures/fig6_assets/\sceneid_\field.jpg}};
  }
\end{tikzpicture}%

%% file: tables/tab4_threejs.tex
\begin{table}[!t]
  \caption{\textbf{Three.js control fidelity.} $N$ counts clips per method. Accuracies are percentages. Relative ATE excludes pure rotations.}
  \label{tab:threejs_control}
  \centering
  \small
  \setlength{\tabcolsep}{2pt}
  \renewcommand{\arraystretch}{1.00}
  \begin{tabular*}{\columnwidth}{@{\extracolsep{\fill}}lccc@{}}
    \toprule
    Metric & $N$ & Wan2.2 & ProxyAnything \\
    \midrule
    \multicolumn{4}{@{}l}{\textit{Geometric control}} \\
    Motion direction acc. $\uparrow$ & 120 & 26.7 & \textbf{99.2} \\
    Rotation error ($^\circ$) $\downarrow$ & 132 & 8.30 & \textbf{1.45} \\
    Relative ATE $\downarrow$ & 120 & 0.1741 & \textbf{0.0427} \\
    \midrule
    \multicolumn{4}{@{}l}{\textit{Semantic control}} \\
    Perspective switch $\uparrow$ & \phantom{0}30 & 50.0 & \textbf{83.3} \\
    Subject action $\uparrow$ & \phantom{0}60 & 64.2 & \textbf{89.2} \\
    Event edit $\uparrow$ & \phantom{0}90 & 84.4 & \textbf{88.3} \\
    \textbf{Semantic accuracy} $\uparrow$ & 180 & 71.9 & \textbf{87.8} \\
    \bottomrule
  \end{tabular*}
\end{table}

%% file: sections/06_conclusion.tex
\section{Conclusion}
\label{sec:conclusion}

We introduced \method{}, a Video-to-Proxy model that bootstraps video supervision from paired images. By synthesizing low-poly views along the recorded camera path, we built \dataset{}, a collection of 208,067 aligned video--proxy pairs. On Core150, we held the renderer fixed and replaced the proxies predicted by ProxyVerse with ours. This change alone reduced relative depth error by 37.1\%.

A renderer trained on these pairs also follows camera paths and edits in unseen Three.js scenes without fine-tuning. This shared proxy representation thus lets Code World Models learn from real footage without recovering a program for each video.

%% file: sections/07_appendix.tex
\section{Training and Inference}
\label{app:impl}

\input{tables/tab5_implementation}

\paragraph{Image supervision.}
We sample SpatialVID-HQ and gameplay images with equal probability during Stage~1. Each pair contains an RGB frame and its proxy at the same viewpoint. We train the rank-32 adapter for 2,432 updates with AdamW and merge it into \texttt{H3-Image} for six-step sampling. Stage~2 uses this model on the first, middle and last frames. At test time we need only the first proxy.

\paragraph{Selecting video windows.}
For each frame $t$, let $a_t$ be the larger of its two adjacent jump scores, $d_t$ the local drift score and $c_t$ the geometric mean of two contextual drift scores. Let $h_i$ denote the drift prior for clip $i$. For each nonempty candidate window $w$ in \cref{sec:method_stage2}, we compute
\[
  g_w(x,b)=\sqrt{\frac{1}{|w|}\sum_{t\in w}x_t^2}
       +b\max_{t\in w}x_t+0.8\max_{t\in w}a_t,
  \qquad
  R_i(w)=(0.4+h_i)^{0.65}\sqrt{g_w(d,0.25)\,g_w(c,0.35)} .
\]
We set $R_i(\varnothing)=0$. The global selection in \cref{sec:method_stage2} retains 20,932 clips. We exclude 2,209 clips from held-out source groups before constructing the Stage~3 training batches.

\paragraph{Joint training.}
We apply the same Ken Burns crop trajectory to the RGB and proxy frames of each selected clip. This adds 4,681 augmented examples to 18,723 originals. We distribute these 23,404 samples across 1,463 batches of 16, assigning zero weight to the four padding slots. We then run 250 cycles of one image batch, one video batch and a second image batch. The video batches reuse 3,200 originals and 800 augmented samples. Across all 500 image updates, we use 6,400 gameplay pairs and 1,600 pairs from SpatialVID-HQ.

The same rank-32 adapter updates the query, key, value and output projections in the transformer blocks for both tasks. We use AdamW with weight decay 0.01 and clip the gradient norm at 1. The complete schedule comprises 2,213 updates.

\paragraph{Sampling.}
For native inference we use the learned task adapter alone at $1024\times576$ with either 40 or eight steps. The Turbo v1.1 comparison adds the acceleration adapter at $1344\times768$. Both eight-step runs use identical task weights, the same 100 source clips and the same first-frame proxies on \spatialbench{}.

\paragraph{P2V renderer.}
We train the 1.74B-parameter VACE ControlNet branch~\cite{jiang2025vace,zhang2023controlnet} for 18,576 updates with the backbone, text encoder and autoencoder frozen. We first sample batches of 16 from 67,259 pairs. After 4,206 updates (22.6\% in \cref{fig:training_progress}), we sample from \dataset{} in batches of 16 SpatialVID-HQ and 16 indoor or driving pairs. For the last 3,500 updates, the sampling pool expands to 208,211 pairs.

\clearpage
\section{V2P Benchmarks}
\label{app:game100}

\paragraph{\spatialbench{}.}
We draw 100 clips without replacement from the 282,604 SpatialVID-HQ videos with at least $124/24$ seconds of footage at 24\,fps or higher (seed 42). We center a 124-frame window in each video and take the first source frame in each $1/24$-second bin. None of the 100 source IDs occurs among the 18,723 Stage~3 videos or 1,600 real training images.

\paragraph{\gamebench{}.}
We sample one 124-frame window per game at 20\,fps (seed 1207). Stage~3 uses real videos for temporal supervision. Its 6,400 game images share 19 source recordings with \gamebench{}, but none falls inside a test window when matched by recording ID and frame index. The manifest lists frame ranges and per-stage checks.

\input{tables/tab_game100}

\clearpage
\section{V2P Evaluation}
\label{app:v2p_metrics}
\begingroup
\setlength{\parskip}{3pt}
\setlength{\intextsep}{7pt}
\setlength{\abovedisplayskip}{5pt}
\setlength{\belowdisplayskip}{5pt}

\subsection{Camera Motion, Appearance and Temporal Consistency}
\label{app:v2p_camera}

\textbf{Rotation and Warp.}
We compare VGGT~\cite{wang2025vggt} relative rotations $R_{t+\ell}R_t^\top$ by geodesic angle, averaging over starts $t$, lags $\ell$ of 0.25, 1 and 2\,s, then clips. Warp averages absolute proxy RGB differences over 123 adjacent pairs at $320\times180$ aligned by forward--backward consistent source flow~\cite{kroeger2016dis}.

\textbf{FID and Style.}
FID~\cite{heusel2017fid} compares all 12,400 frames to 300 in-domain proxy images. We track a $4\times4$ grid of tiles back to the first proxy using source flow. Style averages $100\exp(-D)$ over supported tiles, frames and clips, where $D$ averages texture, color and sharpness distances to the aligned tile. All real clips and 99 game clips have support.

\textbf{Jump.}
We motion-compensate each stream at $448\times252$. Let $A_t^X(c,\tau)$ denote the fraction of pixels in cell $c$ of a $6\times8$ grid with exposure-normalized RGB residual above $\tau$ after morphological opening. We suppress cells with source activity in a $3\times3$ neighborhood over three adjacent frame pairs, denoted by $\mathcal N(t,c)$.
\[
  \mathrm{Jump}=100\max_t\frac{1}{48}\sum_c A_t^P(c,0.10)\,
  \mathbf{1}\!\left[\max_{(u,j)\in\mathcal N(t,c)} A_u^V(j,0.05)<0.05\right].
\]

\textbf{Drift.}
Along source tracks we take the larger of DINOv3 cosine distance and mean absolute RGB change, minimizing over a $3\times3$ patch neighborhood. With $r_{t,k}=[d^P_{t,k}-d^V_{t,k}]_+$ at lag $k$, we average $\min(r_{t,-k},r_{t,k})$ over tracks when at least half are visible. Drift is 100 times the peak five-frame mean over $k\in\{8,16,24\}$. This covers 99 real and 91 game clips.

\subsection{Object Preservation}
\label{app:v2p_objects}

We sample two noninitial frames per temporal quartile of frames with source detections. Grounding DINO~\cite{liu2023grounding} and SAM ViT-B~\cite{kirillov2023sam} cover 44 classes. We refine person masks independently on each side without method labels. We keep up to 12 boxes per frame from DeepSeek-V4.1-Flash~\cite{deepseek2026flash} and detector boxes at confidence $\geq0.35$, relaxed to $0.20$ for IoU $\geq0.50$ with a DeepSeek box. We select among four SAM masks per box by quality, stability and box agreement, then remove duplicate instances within each frame.

For $N$ source instances and mask IoUs $u_{ij}$ at $384\times216$, we optimize same-class one-to-one matches $M$ separately.
\[
  \mathrm{IoU}=\frac{100w}{N}\max_M\sum_{(i,j)\in M}u_{ij},
  \qquad
  \mathrm{Rec.@50}=\frac{100w}{N}\max_M\sum_{(i,j)\in M}\mathbf{1}[u_{ij}\geq0.50].
\]
We train a ridge regressor on frozen CLIP ViT-L/14 features~\cite{radford2021clip} from separate scenes. Proxies are positives. Negatives include RGB frames, blurred copies and half-source composites. For output score $s$ we use $w=\operatorname{sigmoid}((s-0.096483)/0.204435)$. We average by stratum size and equally over clips without renormalizing by $w$. On the five real frames left without source instances after mask review, every method receives a score of zero.

\subsection{Aggregation and Ablations}
\label{app:v2p_scores}
\label{app:v2p_full}

\Cref{tab:v2p_main} averages eight ranks per benchmark using unrounded values and midranks for ties. In \cref{tab:v2p_ablation,tab:app_v2p_ablation}, Score is $100\sum_k r_k/8$. For the best of five values $b_k$, $r_k=x_k/b_k$ for IoU, recall and Style and $r_k=b_k/x_k$ for errors. Video-Only uses the 1,713 video updates of Joint. Image-Only starts from the base model and uses the same 500 image batches in the same order as Joint.

We estimate unadjusted 95\% intervals for IoU and recall differences (points) with 10,000 paired bootstrap draws of clips. On \gamebench{}, eight steps minus Ditto gives $0.27$ $[-1.49,2.02]$ and $0.31$ $[-2.19,2.82]$. On \spatialbench{}, 40 steps minus Bernini gives $2.18$ $[0.72,3.72]$ and $3.27$ $[1.09,5.58]$.

\input{tables/tab9_v2p_ablation}
\endgroup

\clearpage
\section{Core150 Reconstruction}
\label{app:core150_domains}
\begingroup
\setlength{\parskip}{3pt}
\setlength{\intextsep}{8pt}

\textbf{Test windows.}
We use 60 driving (nuScenes, Waymo~\cite{waymo_open_dataset}, the NVIDIA Physical AI AV Dataset~\cite{nvidiaPhysicalAI}), 50 indoor (Nymeria) and 40 outdoor windows. The outdoor windows comprise 30 from Sekai~\cite{li2025sekai} and 10 from MiraData~\cite{ju2024miradata} in the ProxyVerse-15K test split~\cite{gong2026proxyverse}. We use the MiraData windows only for evaluation and exclude them and their proxies from our release. Each system uses its own renderer end to end. For the shared renderer we fix \texttt{H3-Ref2VA}, prompt, seed and first RGB frame. We repeat the last of 49 proxy frames to fill 124 inputs at 24\,fps and match the first 49 outputs by frame index.

\textbf{Metrics.}
We omit the first frame. We compute LPIPS~\cite{zhang2018lpips}, PSNR and SSIM on frames 1--48, FVD-16~\cite{unterthiner2019fvd} on frames 1--16 and \href{https://github.com/yyfz/Pi3}{Pi3X}~\cite{wang2025pi3} errors on frames $4,8,\ldots,48$. Relative ATE excludes four driving windows with at most 0.5\,m of travel, leaving 146 windows. We multiply VBench~\cite{huang2024vbench} scores by 100 before averaging across windows.

\input{tables/tab_core150_domains}

\textbf{Paired intervals.}
We draw 10,000 paired bootstrap samples of 110 recording groups within sources, including 20 Nymeria recordings and 14 nuScenes logs. We preserve each source's share of valid windows and recompute FVD-16 per draw.

\input{tables/tab_core150_paired}

\textbf{Reconstruction score.}
For \cref{fig:training_progress}(a), $b_j$ is the minimum error for metric $j$ across ProxyVerse and the first 14 evaluations of \method{}. We keep these reference values fixed for all 21 evaluations. The six components carry equal weight.
\[
 e = \bigl(\mathrm{LPIPS},\,\mathrm{Rot.},\,\mathrm{Rel.\ ATE},\,\mathrm{AbsRel},\,
  10^{-\mathrm{PSNR}/20},\,1-\mathrm{SSIM}\bigr),
 \qquad S(e)=\frac{100}{6}\sum_{j=1}^{6}\min\{1,b_j/e_j\}.
\]

\textbf{Source checks.}
No nuScenes scene, Waymo segment or Nymeria recording ID matched a training ID. Of the 24 nuScenes test scenes, 19 share 10 logs with training. File and downsampled first-frame hashes yielded no matches between 206,326 training videos and 150 references. SpatialVID-HQ lacks shared upstream IDs for the outdoor sources.

\endgroup

\clearpage
\section{Three.js Control and Additional Examples}
\label{app:qualitative}
\setlength{\intextsep}{9pt}

\begingroup
\small
\paragraph{Paired edits.}
For each scene, we generate a photorealistic first frame from the opening view. Both methods use the same image, scene description, three seeds, and 40-step sampling schedule for two edits (300 clips per method). Each clip has 121 frames at $832\times480$ and 24\,fps. We bootstrap paired differences by resampling scenes within tasks 10,000 times, keeping both branches and all seeds together.

\paragraph{Camera motion.}
We compare Pi3X~\cite{wang2025pi3} and scripted poses at frames $4,8,\ldots,120$. For navigation, we express motion relative to the camera at frame 24, just before the branches diverge. We average the last six samples and test the sign of the relevant yaw or pitch change (at least $3^\circ$) or displacement along the specified axis (at least 0.01 in Pi3X units and half the total displacement). In one scene both paths move left, so we match the concatenated mean displacements over four equal intervals to the closer script by cosine similarity. We require displacement of at least 0.01, similarity of 0.5 or higher, and a margin of at least 0.002. Motions below threshold count as misses. The rule identifies all 40 navigation proxies correctly.

For trajectory errors, we include two additional scenes with continuous motion (overtaking and skiing). We measure rotation relative to frame 4 and divide the Sim(3)-aligned position RMSE by path length, omitting 12 pure rotations from the latter metric.

\paragraph{Semantic edits.}
For each non-navigation scene, we ask \texttt{DeepSeek-v4.1-flash} about one visible difference between branches. We show the first and last shared frames and 14 evenly spaced frames from divergence to the end. We present the two options in both orders and average the scores per clip (1 for the scripted answer, 0 otherwise, including abstentions). We refined the questions on 60 labeled proxies (114 of 120 answers correct). Reversing the order changes 33 of 180 answers for Wan2.2 and 16 of 180 for our renderer.
\endgroup

\begin{figure}[!ht]
  \centering
  \includegraphics[width=0.69\textwidth]{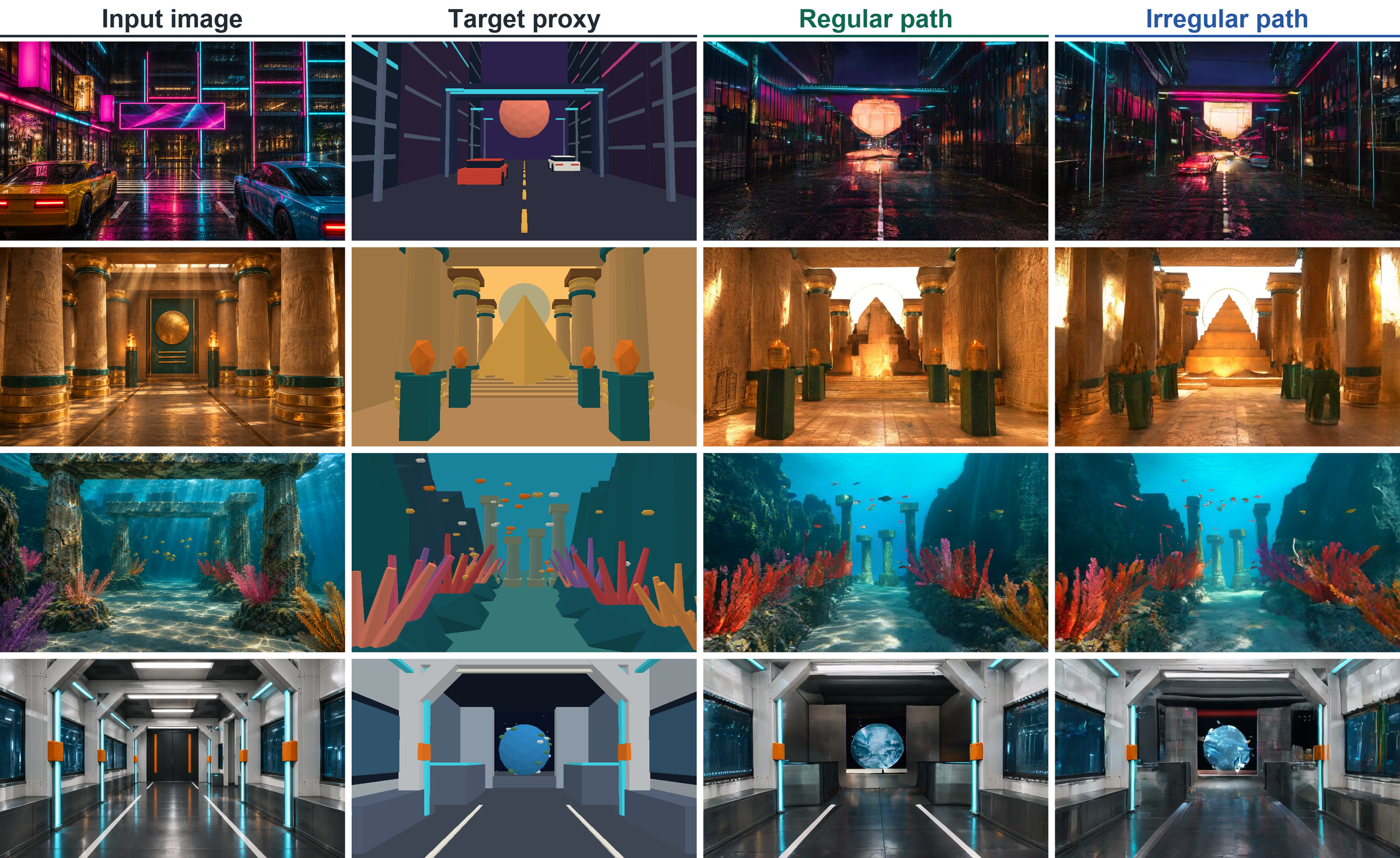}
  \caption{\textbf{Different paths to the same pose.} Each pair starts from the same image and follows two paths of about 29\,m. No mesh in the opening view remains visible at the target pose. The last two columns show the final RGB frames.}
  \label{fig:app_camera}
\end{figure}

\begin{figure}[!ht]
  \centering
  \includegraphics[width=0.69\textwidth]{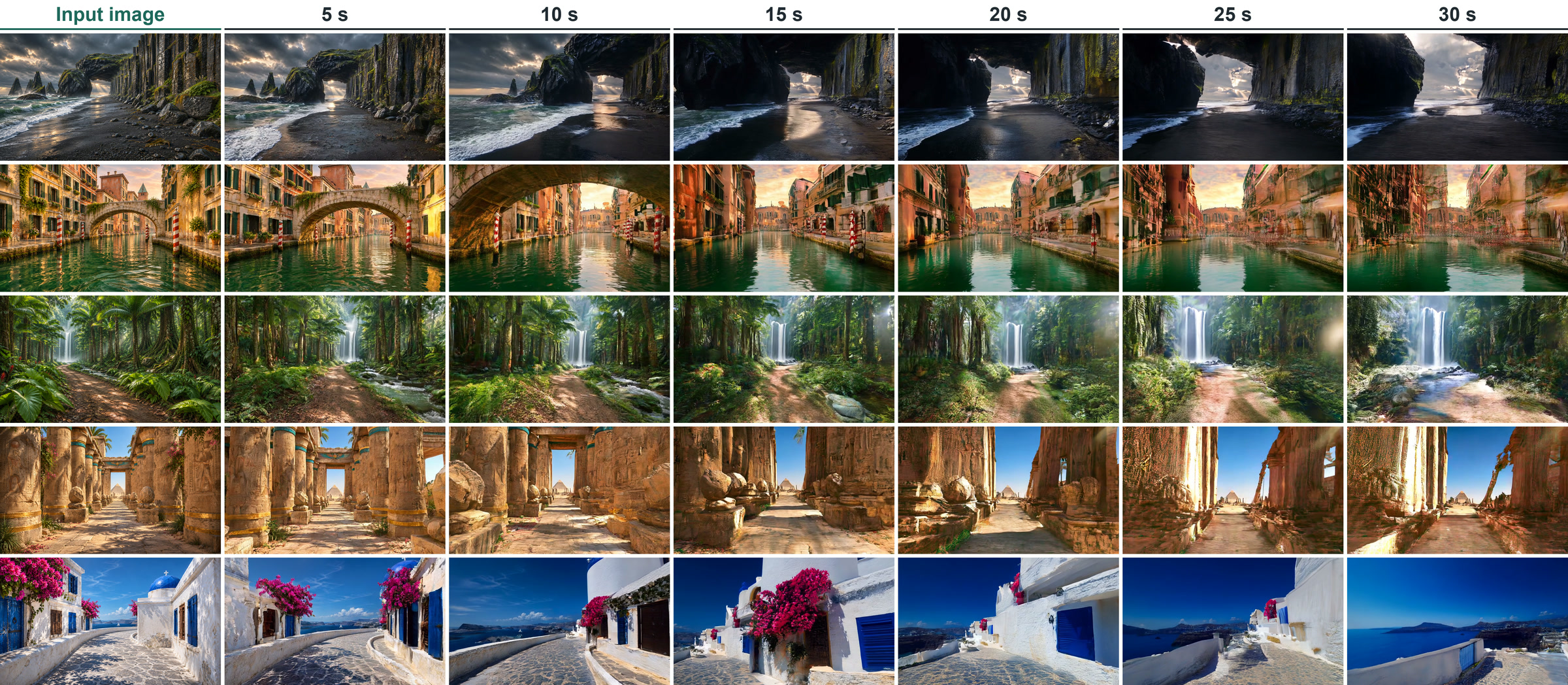}
  \caption{\textbf{Outdoor exploration over 30 seconds.} Each route spans 48--50\,m. We condition each new window on the last RGB frame of its predecessor. Six windows with shared boundaries yield 721 frames at 24\,fps.}
  \label{fig:app_outdoor30}
\end{figure}

\clearpage
\begin{figure}[!ht]
  \centering
  \includegraphics[width=0.99\textwidth]{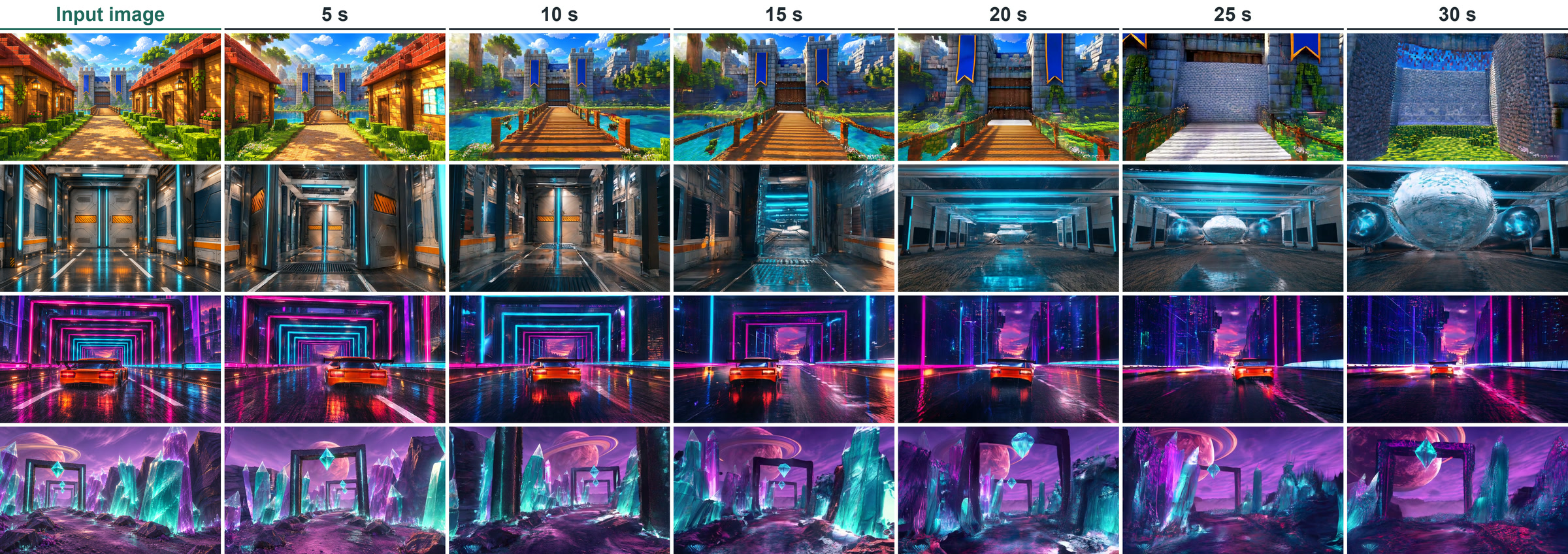}
  \caption{\textbf{Game-world exploration over 30 seconds.} We use the same six-window protocol in a voxel village, a hangar, a neon highway and a crystal canyon. Each row shows the input image followed by generated frames at five-second intervals.}
  \label{fig:app_game30}
\end{figure}

\begin{figure}[!ht]
  \centering
  \includegraphics[width=0.95\textwidth]{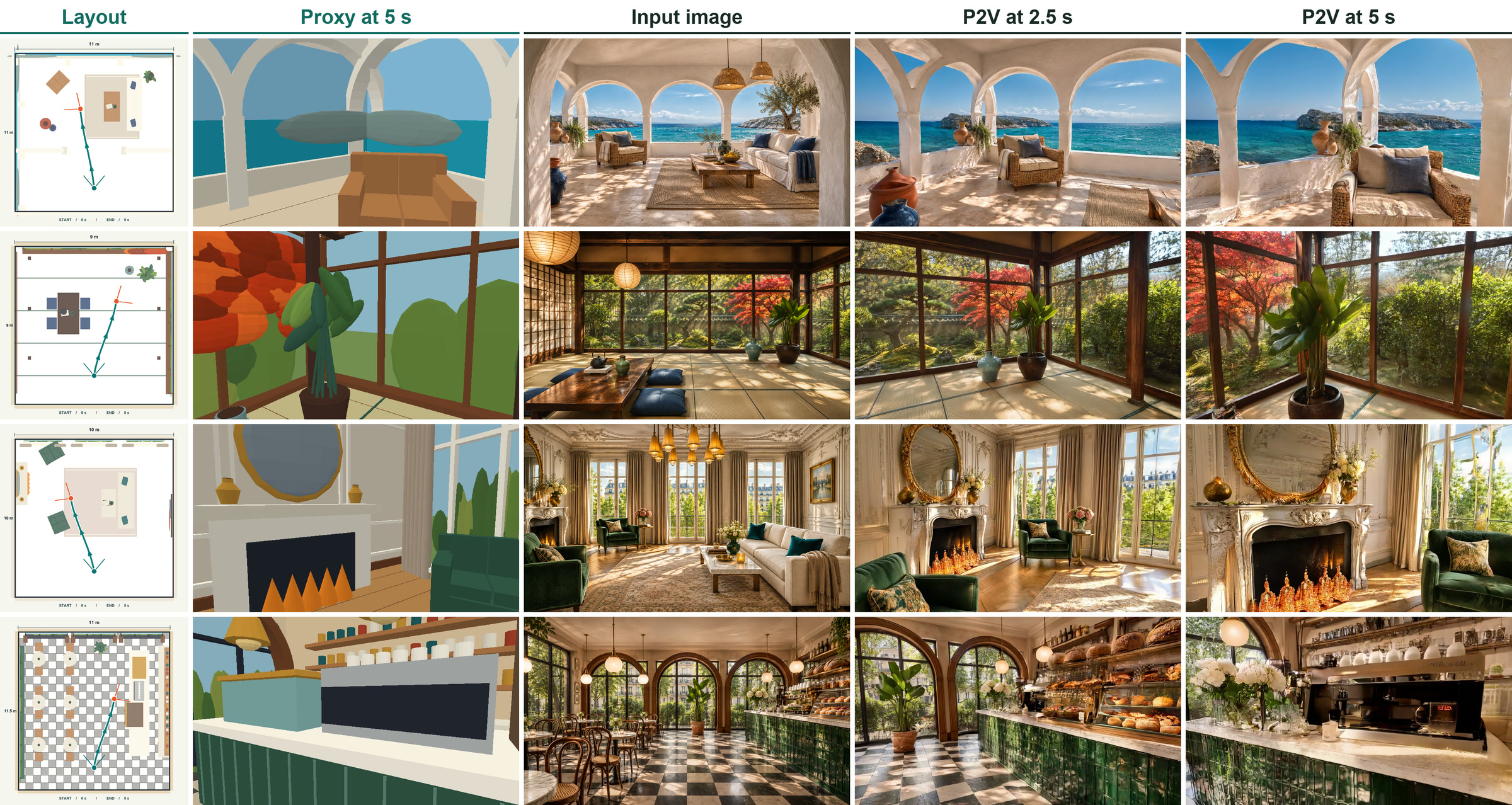}
  \caption{\textbf{Indoor walkthroughs.} The four routes turn $53^\circ$--$59^\circ$ in yaw. Each row shows the path, target proxy at 5\,s, input image and generated frames at 2.5\,s and 5\,s. We use the floor plan only for visualization.}
  \label{fig:app_indoor}
\end{figure}

%% file: tables/tab5_implementation.tex
\begin{table}[!ht]
  \caption{\textbf{Training and inference settings} for the three V2P stages of \method{} and the downstream P2V renderer.}
  \label{tab:app_hyperparams}
  \centering
  \small
  \setlength{\tabcolsep}{3pt}
  \renewcommand{\arraystretch}{1.08}
  \newcommand{\configstage}[1]{\textcolor{scoreink}{\textbf{#1}}}
  \newcommand{\configmodel}[1]{\textcolor{paperMuted}{\texttt{#1}}}
  \newcommand{\configrule}{\arrayrulecolor{paperRule}\midrule[0.4pt]\arrayrulecolor{black}}
  \begin{tabular*}{\linewidth}{@{\extracolsep{\fill}}lllcl@{}}
    \toprule
    \textbf{Stage and backbone} & \textbf{Data or inputs} & \textbf{Training} & \textbf{Learning rate} & \textbf{Inference} \\
    \midrule
    \configstage{1\enspace Image V2P} & 15,227 image pairs & Rank-32 LoRA & \multirow{2}{*}{$5\times10^{-5}$} & 6 native PDD steps \\
    \configmodel{H3-Image} & 7,763 real, 7,464 game & AdamW & & Merged LoRA \\
    \configrule
    \configstage{2\enspace Video bootstrap} & Depth and captions & \multirow{2}{*}{Frozen generator} & \multirow{2}{*}{---} & 40 steps at $1024\times576$ \\
    \configmodel{H3-Union-v2} & 3 proxy keyframes & & & 124 frames at 24\,fps \\
    \configrule
    \configstage{3\enspace Joint V2P} & 23,404 video samples & Shared rank-32 LoRA & \multirow{2}{*}{$10^{-5}$} & \textbf{8 native steps} \\
    \configmodel{H3-Ref2VA} & 8,000 image pairs & 1,463 video + 750 joint updates & & First-frame proxy \\
    \configrule
    \configstage{P2V renderer} & 208K pairs at native fps & 10-block VACE ControlNet & \multirow{2}{*}{$5\times10^{-5}$} & 40 steps \\
    \configmodel{Wan2.2-TI2V-5B} & \dataset{} & Frozen DiT, VAE and UMT5 & & 49 frames on Core150 \\
    \bottomrule
  \end{tabular*}
\end{table}

%% file: tables/tab_game100.tex
\begin{table}[!ht]
  \caption{\textbf{\gamebench{} sources.} Rec. gives the exact start $t$ in the recording (seconds) for $[t,t+6.20)$. YT is the approximate YouTube start from preview matching, rounded down to the second. Each ID links to that time.}
  \label{tab:app_game100}
  \centering
  \fontsize{8}{9.2}\selectfont
  \setlength{\tabcolsep}{1.5pt}
  \newcommand{\gamename}[1]{\setbox0=\hbox{#1}\ifdim\wd0>92pt\resizebox{92pt}{!}{#1}\else#1\fi}
  \newcommand{\gameclip}[6]{\textcolor{paperMuted}{#1} & \gamename{#2} & \href{https://www.youtube.com/watch?v=#3#6}{\texttt{\detokenize{#3}}} & #4 & #5}
  \newcommand{\gamehead}{\textbf{No.} & \textbf{Game} & \textbf{YouTube ID} & \textbf{Rec.} & \textbf{YT}}
  \begin{tabular*}{\linewidth}{@{\extracolsep{\fill}}rllrr@{\hspace{12pt}}rllrr@{}}
    \toprule
    \gamehead & \gamehead \\
    \midrule
    \gameclip{001}{A Plague Tale: Innocence}{6qqB_QWs1MY}{6.20}{456}{\&t=456s} & \gameclip{051}{MGS V: Ground Zeroes}{RX-dNyJ7c-Y}{6.40}{818}{\&t=818s} \\
    \gameclip{002}{Ace Combat 7}{PfuJeNgNoks}{24.80}{219}{\&t=219s} & \gameclip{052}{Minecraft: Story Mode}{MdoQf6YlGbg}{6.20}{1699}{\&t=1699s} \\
    \gameclip{003}{Alone in the Dark}{04QRewd5EEc}{6.20}{2866}{\&t=2866s} & \gameclip{053}{Mirror's Edge Catalyst}{wcZXXMcJLr4}{13.75}{126}{\&t=126s} \\
    \gameclip{004}{ARK: Survival Ascended}{lW4DAX6IHCk}{24.80}{3733}{\&t=3733s} & \gameclip{054}{Monkey King: Hero Is Back}{OTH2nQbwHDc}{12.40}{978}{\&t=978s} \\
    \gameclip{005}{Armored Core VI}{kRzI2O1EJ2I}{12.40}{88}{\&t=88s} & \gameclip{055}{Monster Hunter Wilds}{9akjo8_C-3Y}{6.20}{614}{\&t=614s} \\
    \gameclip{006}{Assassin's Creed Valhalla}{xmPiz1N9aa0}{12.40}{1612}{\&t=1612s} & \gameclip{056}{MotoGP 26}{N0_CFBEF9Ew}{6.20}{751}{\&t=751s} \\
    \gameclip{007}{Astro Bot}{poSMhvjBjOU}{18.00}{196}{\&t=196s} & \gameclip{057}{Nioh 2}{f_5U06gnp-Q}{6.20}{3133}{\&t=3133s} \\
    \gameclip{008}{Avatar: Frontiers of Pandora}{q4eh_igTQ5s}{52.55}{309}{\&t=309s} & \gameclip{058}{Pragmata}{jTCf8eZyZFg}{6.20}{442}{\&t=442s} \\
    \gameclip{009}{Banishers: Ghosts of New Eden}{vViYjjNJICw}{6.20}{436}{\&t=436s} & \gameclip{059}{Quantum Break}{GqeK9GszSy0}{6.20}{1129}{\&t=1129s} \\
    \gameclip{010}{Battlefield 2042}{QQp2xGZ5XvA}{12.40}{886}{\&t=886s} & \gameclip{060}{Ratchet \& Clank: Rift Apart}{7cvD6Neb5Ks}{17.25}{153}{\&t=153s} \\
    \cmidrule(lr){1-5}\cmidrule(lr){6-10}
    \gameclip{011}{Battlefield 4}{xDMOA_Na9r0}{31.00}{1799}{\&t=1799s} & \gameclip{061}{Returnal}{pjOZ344rgpM}{8.20}{731}{\&t=731s} \\
    \gameclip{012}{Bayonetta}{8RiBZCB_Nsc}{12.40}{1146}{\&t=1146s} & \gameclip{062}{Rise of the Ronin}{XnMfNJaRvV4}{6.40}{6627}{\&t=6627s} \\
    \gameclip{013}{Bayonetta 3}{ohCKkMjz1jE}{25.75}{3548}{\&t=3548s} & \gameclip{063}{Rise of the Tomb Raider}{ZH0U84mA-YI}{14.20}{1815}{\&t=1815s} \\
    \gameclip{014}{Biomutant}{rC7mCqaK7vI}{18.60}{348}{\&t=348s} & \gameclip{064}{Ryse: Son of Rome}{QGqinuAIx-4}{24.55}{2853}{\&t=2853s} \\
    \gameclip{015}{Call of Duty}{BinlxveXnbQ}{6.20}{164}{\&t=164s} & \gameclip{065}{Sand Land}{gUY4LwQcFdQ}{6.20}{1436}{\&t=1436s} \\
    \gameclip{016}{CoD: Modern Warfare II (2022)}{fMtqBuLORKc}{87.75}{8285}{\&t=8285s} & \gameclip{066}{Scars Above}{Osjrcxwxm3Q}{6.20}{568}{\&t=568s} \\
    \gameclip{017}{Call of Duty: WWII}{44qj6I8g-oM}{7.00}{533}{\&t=533s} & \gameclip{067}{Sea of Solitude}{zK_49qr9zAU}{24.80}{168}{\&t=168s} \\
    \gameclip{018}{Clair Obscur: Expedition 33}{9GNoZ42HdyU}{45.20}{512}{\&t=512s} & \gameclip{068}{Shadow of the Colossus}{8wfnjSd_drw}{20.05}{1628}{\&t=1628s} \\
    \gameclip{019}{Dead Space Remake}{SaztouCpyT0}{71.85}{21714}{\&t=21714s} & \gameclip{069}{Silent Hill f}{GmaKvtN88Fk}{24.80}{4904}{\&t=4904s} \\
    \gameclip{020}{Detroit: Become Human}{rszUww0ITP0}{9.95}{88}{\&t=88s} & \gameclip{070}{Soulstice}{BglZ9E7lKXU}{14.20}{764}{\&t=764s} \\
    \cmidrule(lr){1-5}\cmidrule(lr){6-10}
    \gameclip{021}{Devil May Cry 5}{haSkPnmJmQY}{8.00}{2004}{\&t=2004s} & \gameclip{071}{Spirit of the North}{cc_u3wCpZOg}{6.20}{371}{\&t=371s} \\
    \gameclip{022}{DiRT Rally 2.0}{DCIptFAX0Xk}{12.40}{290}{\&t=290s} & \gameclip{072}{Splinter Cell: Blacklist}{8RwwTe2r3y8}{26.60}{86}{\&t=86s} \\
    \gameclip{023}{Dragon Ball Xenoverse 2}{gU6r4fcIs7E}{18.60}{4963}{\&t=4963s} & \gameclip{073}{Stray}{4H1Nn-43_p8}{44.95}{10403}{\&t=10403s} \\
    \gameclip{024}{Dragon's Dogma 2}{QtyQJTTvgSE}{6.95}{863}{\&t=863s} & \gameclip{074}{Captain Spirit}{qfQti_7wZpU}{6.20}{1092}{\&t=1092s} \\
    \gameclip{025}{F1 22}{5UMXMRv3jyQ}{12.40}{72}{\&t=72s} & \gameclip{075}{The Callisto Protocol}{hSi5Npac_fA}{7.35}{429}{\&t=429s} \\
    \gameclip{026}{Fallout 4}{STi_zvdRDUI}{76.20}{563}{\&t=563s} & \gameclip{076}{The Chant}{jFyrXHmt_T8}{18.20}{3620}{\&t=3620s} \\
    \gameclip{027}{Far Cry 3}{_D3Kphq2nc8}{6.20}{1325}{\&t=1325s} & \gameclip{077}{The Council}{QmwqQWRN2_g}{6.20}{6982}{\&t=6982s} \\
    \gameclip{028}{Far Cry 4}{NqQ-9OYmLto}{19.95}{622}{\&t=622s} & \gameclip{078}{The Crew 2}{HvhNeGBT_Y0}{18.60}{78}{\&t=78s} \\
    \gameclip{029}{Far Cry 5}{q7QxDaK-P60}{6.20}{66}{\&t=66s} & \gameclip{079}{The Last Guardian}{w8orfN-2JNg}{12.35}{924}{\&t=924s} \\
    \gameclip{030}{Final Fantasy VII Rebirth}{0_d5o9PEIjs}{18.60}{12347}{\&t=12347s} & \gameclip{080}{The Last of Us}{ZazmIsyG_VA}{41.85}{101}{\&t=101s} \\
    \cmidrule(lr){1-5}\cmidrule(lr){6-10}
    \gameclip{031}{Final Fantasy VII Remake}{AnDPvHCujmI}{18.60}{6107}{\&t=6107s} & \gameclip{081}{The Last of Us Part I}{Yw6YjANZPdg}{14.20}{421}{\&t=421s} \\
    \gameclip{032}{Gears of War 4}{dhg7CBPE_xk}{6.60}{1107}{\&t=1107s} & \gameclip{082}{The Last of Us Part II}{jFzT3ka_yoY}{14.20}{74}{\&t=74s} \\
    \gameclip{033}{Ghost Recon Breakpoint}{-pdMXuc1Vk8}{6.20}{66}{\&t=66s} & \gameclip{083}{Zelda: Tears of the Kingdom}{R6Z8Zuo-7N4}{51.40}{344}{\&t=344s} \\
    \gameclip{034}{God of War (2018)}{iPH4wM5L1aE}{24.50}{1781}{\&t=1781s} & \gameclip{084}{The Sinking City}{nAnEuEk4Cpc}{6.20}{66}{\&t=66s} \\
    \gameclip{035}{God of War}{EGLJA6R5MVs}{12.40}{2337}{\&t=2337s} & \gameclip{085}{The Walking Dead S2}{wbNVT9uNAKU}{6.20}{167}{\&t=167s} \\
    \gameclip{036}{Godfall}{YZAHbRqg3XU}{20.80}{930}{\&t=930s} & \gameclip{086}{Walking Dead: Final Season}{OjtgtJM0kpw}{6.20}{340}{\&t=340s} \\
    \gameclip{037}{Halo Infinite}{P5Q6vV5Yauo}{14.25}{242}{\&t=242s} & \gameclip{087}{Titanfall 2}{THc5GGGQ7aE}{6.20}{379}{\&t=379s} \\
    \gameclip{038}{Hellblade: Senua's Sacrifice}{rteBLfqiFj8}{55.80}{1633}{\&t=1633s} & \gameclip{088}{Tomb Raider}{SLnn_nKquQ0}{6.20}{309}{\&t=309s} \\
    \gameclip{039}{Hogwarts Legacy}{AElAee5dfR4}{14.20}{3864}{\&t=3864s} & \gameclip{089}{TRON: Evolution}{GTvoIyXxvPg}{19.40}{1344}{\&t=1344s} \\
    \gameclip{040}{Immortals of Aveum}{C0v4HAHskvk}{22.00}{23044}{\&t=23044s} & \gameclip{090}{Uncharted}{PkP4Hlx3aEY}{24.80}{914}{\&t=914s} \\
    \cmidrule(lr){1-5}\cmidrule(lr){6-10}
    \gameclip{041}{Infamous Second Son}{LCewxY5uTWI}{15.65}{79}{\&t=79s} & \gameclip{091}{Uncharted 3}{AWhkdeCoORg}{6.20}{346}{\&t=346s} \\
    \gameclip{042}{Journey}{z5cErDhwnxE}{37.65}{131}{\&t=131s} & \gameclip{092}{Uncharted: Drake's Fortune}{eByCDCeiGJE}{12.40}{908}{\&t=908s} \\
    \gameclip{043}{Kena: Bridge of Spirits}{YLuUkhzcqrw}{16.85}{1573}{\&t=1573s} & \gameclip{093}{Uncharted: Drake Collection}{eAwGxv3N09U}{25.35}{594}{\&t=594s} \\
    \gameclip{044}{Killzone Shadow Fall}{qOzkTqG_A9g}{12.40}{1758}{\&t=1758s} & \gameclip{094}{Vampire: Swansong}{6TYvx_L7WLE}{14.95}{6444}{\&t=6444s} \\
    \gameclip{045}{Kingdom Hearts III}{0FMpQp9Y3d0}{12.40}{302}{\&t=302s} & \gameclip{095}{Vindictus: Defying Fate}{CcWfTfXtboo}{12.40}{2662}{\&t=2662s} \\
    \gameclip{046}{Life is Strange 2}{k6NpD7qTKjU}{6.20}{2259}{\&t=2259s} & \gameclip{096}{Watch Dogs 2}{LD82QlmC-44}{18.90}{614}{\&t=614s} \\
    \gameclip{047}{MADDEN NFL 17}{w_lR1lSo6OM}{6.20}{592}{\&t=592s} & \gameclip{097}{Werewolf: Earthblood}{V0L1BDTUqE0}{6.20}{3292}{\&t=3292s} \\
    \gameclip{048}{Mafia: The Old Country}{34CYk7VNL1Y}{12.40}{2151}{\&t=2151s} & \gameclip{098}{Where Winds Meet}{AGH9vpwItso}{6.20}{6051}{\&t=6051s} \\
    \gameclip{049}{Guardians of the Galaxy}{vowluOyi9hI}{24.50}{1426}{\&t=1426s} & \gameclip{099}{World War Z}{N5onG-WSos4}{12.40}{434}{\&t=434s} \\
    \gameclip{050}{Spider-Man: Miles Morales}{y_T8sRhpyGY}{7.35}{175}{\&t=175s} & \gameclip{100}{Ys X: Nordics}{uKV13EvrxAo}{9.25}{7927}{\&t=7927s} \\
    \bottomrule
  \end{tabular*}
\end{table}

%% file: tables/tab9_v2p_ablation.tex
\begin{table}[!ht]
  \caption{\textbf{Full \spatialbench{} ablations.} Bold marks the best value per step count. Warp is in units of $10^{-2}$.}
  \label{tab:app_v2p_ablation}
  \centering
  \footnotesize
  \setlength{\tabcolsep}{3.1pt}
  \renewcommand{\arraystretch}{1.12}
  \resizebox{\textwidth}{!}{%
    \begin{tabular}{@{}lc*{8}{c}>{\columncolor{scorebg}\color{scoreink}}c}
      \toprule
      Variant & Steps & Rot.\ ($^\circ$) $\downarrow$ & IoU (\%) $\uparrow$ & Rec.@50 (\%) $\uparrow$ & FID $\downarrow$ & Warp $\downarrow$ & Style $\uparrow$ & Jump (\%) $\downarrow$ & Drift $\downarrow$ & \cellcolor{scoreink}\textcolor{white}{\textbf{Score} $\uparrow$} \\
      \midrule
      Video-Only & 40 & \textbf{0.897} & 25.65 & 28.79 & 126.30 & \textbf{1.247} & 84.14 & 0.114 & 0.728 & 96.49 \\
      Image-Only & 40 & 1.087 & 25.84 & 28.49 & \textbf{124.04} & 1.336 & 80.26 & 0.168 & 0.842 & 87.89 \\
      \textbf{Joint} & 40 & 0.922 & \textbf{26.22} & \textbf{29.49} & 125.13 & 1.264 & \textbf{84.18} & \textbf{0.107} & \textbf{0.645} & \textbf{98.93} \\
      \midrule
      Joint + Turbo v1.1 & 8 & 1.039 & 23.62 & 25.66 & \textbf{125.27} & 1.286 & 82.51 & 0.143 & 0.844 & 88.11 \\
      \textbf{Joint (Native)} & 8 & \textbf{0.916} & \textbf{26.17} & \textbf{29.40} & 125.56 & \textbf{1.217} & \textbf{84.82} & \textbf{0.106} & \textbf{0.661} & \textbf{99.23} \\
      \bottomrule
    \end{tabular}%
  }
\end{table}

%% file: tables/tab_core150_domains.tex
\begin{table}[!ht]
  \caption{\textbf{Core150 by domain.} As in \cref{tab:p2v_core150}, relative ATE excludes four driving windows. FVD-16 is pooled across domains.}
  \label{tab:app_core150}
  \centering
  \footnotesize
  \setlength{\tabcolsep}{3.1pt}
  \renewcommand{\arraystretch}{1.02}
  \resizebox{\textwidth}{!}{%
    \begin{tabular}{@{}lll*{9}{c}@{}}
      \toprule
      Domain & Setting & Proxy source & LPIPS $\downarrow$ & Rot.\ ($^\circ$) $\downarrow$ & Rel.\ ATE $\downarrow$ & AbsRel $\downarrow$ & PSNR $\uparrow$ & SSIM $\uparrow$ & Subj.\ $\uparrow$ & ImgQ $\uparrow$ & Dyn.\ (\%) \\
      \midrule
      \multirow{4}{*}{Driving (60)} & \multirow{2}{*}{End-to-end} & ProxyVerse & 0.3378 & \textbf{1.52} & 0.02771 & 0.1903 & \textbf{19.85} & \textbf{0.6567} & 90.86 & 49.57 & 93.33 \\
       &  & \textbf{ProxyAnything} & \textbf{0.3214} & 1.68 & \textbf{0.01664} & \textbf{0.1723} & 19.37 & 0.6244 & \textbf{91.83} & \textbf{52.57} & 95.00 \\
      \cmidrule(l){2-12}
       & \multirow{2}{*}{H3-Ref2VA} & ProxyVerse & \textbf{0.4455} & 3.31 & 0.03301 & 0.2703 & \textbf{17.03} & \textbf{0.5777} & 92.86 & 54.79 & 100.00 \\
       &  & \textbf{ProxyAnything} & 0.4550 & \textbf{2.60} & \textbf{0.02426} & \textbf{0.2374} & 16.96 & 0.5660 & \textbf{93.26} & \textbf{57.96} & 100.00 \\
      \midrule
      \multirow{4}{*}{Indoor (50)} & \multirow{2}{*}{End-to-end} & ProxyVerse & 0.4360 & 8.56 & 0.08184 & 0.3161 & 16.94 & 0.6569 & 82.59 & 42.99 & 94.00 \\
       &  & \textbf{ProxyAnything} & \textbf{0.3187} & \textbf{4.78} & \textbf{0.07045} & \textbf{0.1175} & \textbf{19.36} & \textbf{0.6977} & \textbf{85.21} & \textbf{47.98} & 92.00 \\
      \cmidrule(l){2-12}
       & \multirow{2}{*}{H3-Ref2VA} & ProxyVerse & 0.5452 & 22.09 & 0.11233 & 0.3718 & 14.29 & 0.5366 & 88.40 & 47.15 & 94.00 \\
       &  & \textbf{ProxyAnything} & \textbf{0.4375} & \textbf{15.91} & \textbf{0.10526} & \textbf{0.2293} & \textbf{16.16} & \textbf{0.5798} & \textbf{88.82} & \textbf{55.49} & 94.00 \\
      \midrule
      \multirow{4}{*}{Outdoor (40)} & \multirow{2}{*}{End-to-end} & ProxyVerse & 0.3634 & 1.45 & 0.11572 & 0.3192 & 15.71 & 0.4070 & \textbf{94.26} & \textbf{67.68} & 60.00 \\
       &  & \textbf{ProxyAnything} & \textbf{0.2474} & \textbf{0.73} & \textbf{0.03647} & \textbf{0.1416} & \textbf{18.01} & \textbf{0.4779} & 93.94 & 67.00 & 95.00 \\
      \cmidrule(l){2-12}
       & \multirow{2}{*}{H3-Ref2VA} & ProxyVerse & 0.5112 & 6.71 & 0.06490 & 0.5005 & 13.02 & 0.3564 & 92.09 & 65.97 & 97.50 \\
       &  & \textbf{ProxyAnything} & \textbf{0.3581} & \textbf{3.43} & \textbf{0.04941} & \textbf{0.2198} & \textbf{15.41} & \textbf{0.4001} & \textbf{94.73} & \textbf{68.05} & 97.50 \\
      \bottomrule
    \end{tabular}%
  }
\end{table}

%% file: tables/tab_core150_paired.tex
\begin{table}[!ht]
  \caption{\textbf{Paired differences on Core150.} $\Delta$ is \method{} minus ProxyVerse, before rounding. Intervals give the 2.5th and 97.5th percentiles of the paired bootstrap distribution. Negative values favor \method{} for the first four metrics and FVD-16.}
  \label{tab:core150_paired}
  \centering
  \footnotesize
  \renewcommand{\arraystretch}{1.02}
  \begin{tabular*}{0.95\textwidth}{@{\extracolsep{\fill}}lrrrr@{}}
    \toprule
    & \multicolumn{2}{c}{End-to-end} & \multicolumn{2}{c}{Frozen H3-Ref2VA} \\
    \cmidrule(lr){2-3}\cmidrule(lr){4-5}
    Metric & $\Delta$ & 95\% interval & $\Delta$ & 95\% interval \\
    \midrule
    LPIPS & $-0.0766$ & $[-0.0922,\ -0.0617]$ & $-0.0729$ & $[-0.0903,\ -0.0555]$ \\
    Rotation ($^\circ$) & $-1.385$ & $[-2.437,\ -0.462]$ & $-3.219$ & $[-4.979,\ -1.549]$ \\
    Relative ATE & $-0.02986$ & $[-0.03909,\ -0.02142]$ & $-0.01003$ & $[-0.01885,\ -0.00167]$ \\
    Depth AbsRel & $-0.1207$ & $[-0.1546,\ -0.0910]$ & $-0.1355$ & $[-0.1791,\ -0.0979]$ \\
    PSNR (dB) & $1.230$ & $[0.828,\ 1.610]$ & $1.234$ & $[0.918,\ 1.561]$ \\
    SSIM & $0.0196$ & $[0.0082,\ 0.0306]$ & $0.0214$ & $[0.0087,\ 0.0325]$ \\
    \midrule
    Subject consistency & $1.18$ & $[0.54,\ 1.92]$ & $1.00$ & $[0.43,\ 1.59]$ \\
    Imaging quality & $2.68$ & $[2.01,\ 3.40]$ & $4.60$ & $[3.22,\ 6.03]$ \\
    Dynamic degree (pp) & $9.33$ & $[4.58,\ 14.22]$ & $0.00$ & $[-3.30,\ 3.23]$ \\
    FVD-16 & $-70.80$ & $[-138.72,\ -61.74]$ & $17.36$ & $[-68.10,\ 92.45]$ \\
    \bottomrule
  \end{tabular*}
\end{table}